\documentclass{article}
\usepackage[utf8]{inputenc}
\usepackage[T1]{fontenc}
\usepackage{microtype}
\usepackage{amsmath,amssymb,amsthm,mathtools}
\usepackage{booktabs,multirow,array,graphicx}
\usepackage{hyperref}
\usepackage[preprint]{icml2027}
\usepackage{tikz,placeins,xurl,etoolbox}
\usepackage[capitalize,noabbrev]{cleveref}
\definecolor{arxivnavy}{RGB}{22,54,98}
\BeforeBeginEnvironment{table}{\par}
\AfterEndEnvironment{table}{\par}
\theoremstyle{definition}

\theoremstyle{plain}
\newtheorem{proposition}{Proposition}
\newtheorem{corollary}{Corollary}
\icmltitlerunning{Shortcut Learning Across Recurrent Depths in Language Models}
\hypersetup{pdfsubject={Shortcut learning and framing sensitivity in recurrent language models}}
\makeatletter
\renewcommand{\printAffiliationsAndNotice}[1]{%
  \global\icml@noticeprintedtrue
  \centerline{\small #1}}
\makeatother
\begin{document}
\twocolumn[
  \icmltitle{Shortcut Learning Across Recurrent Depths in Language Models}
  \begin{icmlauthorlist}
    \icmlauthor{Qunbo Zhou}{}
  \end{icmlauthorlist}
  \printAffiliationsAndNotice{Colby College, Waterville, Maine, USA}
  \centerline{\small\href{mailto:qzhou29@colby.edu}{\texttt{qzhou29@colby.edu}}
    \enspace\textperiodcentered\enspace\href{https://robertzhou.dev}{\texttt{robertzhou.dev}}}
  \icmlkeywords{Machine Learning, Looped Language Models, Framing Sensitivity}
  \vskip 0.3in
]
\begin{abstract}
Looped language models allow additional computation at inference time by repeatedly applying a shared set of parameters. While increasing computational depth can improve reasoning performance, its effect on how models interpret information in a prompt remains less understood. We study how fine-tuning shapes the reliance of looped language models on superficial features of their inputs and find that models with nearly identical accuracy under standard evaluation can differ substantially in whether they follow answer labels or their corresponding definitions. By exchanging components between pretrained and fine-tuned models, we trace this sensitivity in SanSi to changes in the recurrent backbone rather than the decision head. We further find that randomizing option order during training improves robustness at shallow depths, while neutralizing option labels addresses a source of error that can persist through subsequent computation. Across nine paired comparisons on three binary tasks, combining these interventions reduces the range of accuracies under conflicting labels and definitions from 31.3--90.8\% to 88.6--92.7\%.

\end{abstract}
\section{Introduction}
Looped language models (LoopLMs) perform additional computation at inference time by repeatedly applying the same Transformer layers to their intermediate representations. The number of iterations can be varied at inference time, allowing a single model to operate under different computational budgets. Recent work has shown that increasing the number of iterations can improve performance on tasks involving mathematical reasoning, knowledge retrieval, and long-range dependencies \citep{geiping2025huginn,zhu2025ouro}. Studies of the intermediate representations of these models have also found that successive iterations can recover features disrupted earlier in the computation \citep{li2026sharedfeatures}.

Recurrent computation has recently been extended to typed decision models, which assign probabilities to a set of options supplied as part of the input \citep{gan2026sansi}. Each option typically has a name and a definition specifying the conditions under which it should be selected. For example, in a fact verification task, an option named \emph{Supported} might be defined as \emph{the available evidence is sufficient to establish the claim}. A model relying on the conventional meaning of \emph{Supported} would ordinarily arrive at the same decision as one interpreting the accompanying definition.

A support team faces a similar choice when it routes requests to \emph{billing}, \emph{technical}, or \emph{sales}, as in the Jev documentation \citep{typesafe}. A company may move subscription upgrades from billing to sales simply by revising the descriptions of the two departments. An incoming request and the department names can stay exactly the same while the correct destination changes.

The distinction becomes apparent when the meaning of an option name differs from its assigned definition. \citet{sun2026typesafe} and \citet{azizi2026labels} show that several typed decision models continue to follow familiar option names when the definitions associated with them are exchanged. The extent to which this behavior depends on the amount of computation available to the model remains unclear. In a looped model, an initial preference for an option based on its name or position may be revised as the model processes the relationships between the input and the available definitions. Successive iterations may also preserve a preference acquired during fine-tuning.

We study how these preferences develop over the course of recurrent computation in language models fine-tuned for structured decision-making. We vary the correspondence between option names and definitions independently of the order in which the options appear and examine the resulting predictions after each iteration. We find that errors associated with option position are particularly pronounced at early iterations and can diminish considerably with additional computation. Sensitivity to option names, however, can persist through later iterations. The magnitude of this effect varies substantially across fine-tuning runs, even among models with nearly identical accuracy on conventionally presented examples.

In SanSi, we examine the contribution of the recurrent backbone and the decision head to this behavior by exchanging their parameters between pretrained and fine-tuned models. Restoring the pretrained decision head leaves the observed sensitivity largely unchanged, whereas restoring the pretrained backbone substantially reduces it. We further examine how individual iterations respond to changes in the model's internal representations through activation patching. To interpret these results, we develop a simplified model of how positional, lexical, and semantic information contribute to a decision over successive iterations. The model identifies conditions under which additional computation reduces reliance on option position while increasing the influence of option names, even as the representation of the underlying definition improves.

Finally, we investigate how the presentation of answer options during fine-tuning affects the relative influence of these cues. Randomizing option order improves first-iteration accuracy under exchanged definitions in each paired comparison of our training factorial, although models trained with informative option names remain susceptible to conflicting definitions at greater depths. Across nine pairs of fine-tuning runs on the combined evaluation set, accuracy under conflicting names and definitions ranges from 31.3\% to 90.8\% with conventional training and from 88.6\% to 92.7\% when neutral option names are combined with randomized ordering. For existing models, we find that removing or neutralizing option names at inference time can recover much of the accuracy lost under conflicting definitions.

\section{Related Work}
\paragraph{Recurrent computation in language models.}

Universal Transformers \citep{dehghani2019universal} introduced parameter sharing across computational depth in the Transformer architecture. Subsequent work has shown that looped Transformers can learn iterative algorithms and generalize to longer inputs than those encountered during training \citep{giannou2023looped,yang2024looped}. Huginn \citep{geiping2025huginn} and Ouro \citep{zhu2025ouro} extend recurrent computation to pretrained language models, allowing computational depth to vary at inference time.

Recent studies have examined how learned representations evolve across iterations. \citet{li2026sharedfeatures} find that successive iterations share a feature space and can recover features removed through intermediate interventions. \citet{wang2026safebridge} show that the effect of additional computation on safety depends on how a query is presented, with deeper iterations reducing harmful responses to ordinary queries while increasing susceptibility to certain adversarial prompts. We examine a related dependence on input presentation in structured decision-making, where the information conveyed by individual components of the input can be varied independently.

\paragraph{Recurrent typed decision models.}

SanSi \citep{gan2026sansi} adapts a pretrained looped language model to structured decision-making by supervising the predictions obtained after each iteration. \citet{berghaus2026reload} introduce RELOAD, which incorporates a damped recurrent block into conventionally pretrained models and learns to allocate computation according to the input. Both studies report substantial gains on tasks requiring multiple steps of reasoning. We examine how the information underlying a decision changes with computational depth, including cases in which additional iterations have little effect on aggregate accuracy.

\paragraph{Option-label bias and shortcut learning.}

The tendency of neural networks to exploit predictive regularities in their training data has been studied extensively in natural language inference \citep{gururangan2018annotation,mccoy2019right} and more generally as shortcut learning \citep{geirhos2020shortcut}. In multiple-choice settings, model predictions are sensitive to both the position of an answer and the labels used to represent it \citep{zhao2021calibrate,pezeshkpour2024large,zheng2024pride}. Symbol tuning \citep{wei2023symbol} reduces reliance on familiar label semantics by training models to associate arbitrary symbols with task-specific meanings.

Most closely related to our work, \citet{sun2026typesafe} show that exchanging the definitions assigned to familiar option names frequently changes the decisions of typed decision models, an effect substantially reduced with neutral identifiers. \citet{azizi2026labels} trace this behavior in several open-weight models to the inclusion of option labels in the input and demonstrate that removing them restores invariance to label reassignment without modifying model parameters. We investigate how sensitivity to these cues develops during fine-tuning and varies across recurrent iterations. Independently varying option naming and ordering during training also allows us to compare the effects of preventing these dependencies during fine-tuning with those of removing the corresponding cues at inference time.

\section{A Model of Cue Competition Across Recurrent Depths}
\label{sec:theory}

A prompt with two described options offers several routes to the same answer. The model can read the definitions, follow the option headers, or rely on the slot in which an answer usually appears. When these cues agree, accuracy does not reveal which of them is being used, which is the usual setting for shortcut learning~\citep{geirhos2020shortcut}. We describe a small model in which the balance among the three cues changes with recurrent depth. It is a model of decision margins and is not derived from the hidden-state dynamics of Ouro, whose recurrent block is nonlinear and applies normalization within each pass~\citep{zhu2025ouro}.

\subsection{Cue signs and margins}
\label{sec:theory-model}

Fix an item and let $m_f(t)$ be the logit of the correct option minus that of the incorrect option after pass $t$ under framing $f$, so that the prediction is correct when $m_f(t)>0$. Let $d_t$, $s_t$, and $h_t$ denote the strengths at pass $t$ of the definition cue, the slot cue, and the header cue. The definition cue always supports the correct option. The slot cue supports the option in the slot that the correct answer occupies under the canonical order, and the header cue supports the option whose header carries the matching polarity. The four framings differ only in whether the last two cues agree with the definition, as shown in Table~\ref{tab:cue-signs}.

\begin{table*}[t]
\centering\small
\caption{Four presentations of a supported claim. Each option consists of a name and a definition. Bold marks the correct slot, not a cue shown to the model. The final column gives the predicted margin under the additive model.}
\label{tab:cue-signs}
\begin{tabular}{@{}llll@{}}
\toprule
Change & First option & Second option & Margin \\
\midrule
None ($C$) & \textbf{Supported}: entails & Refuted: contradicts & $d_t+s_t+h_t$\\
Order ($O$) & Refuted: contradicts & \textbf{Supported}: entails & $d_t-s_t+h_t$\\
Names ($P$) & \textbf{Refuted}: entails & Supported: contradicts & $d_t+s_t-h_t$\\
Definitions ($D$) & Supported: contradicts & \textbf{Refuted}: entails & $d_t-s_t-h_t$\\
\bottomrule
\end{tabular}
\end{table*}

Because three strengths determine four margins, the margins satisfy one linear constraint at every pass,
\begin{equation}
  m_D(t) = m_O(t) + m_P(t) - m_C(t).
  \label{eq:additive}
\end{equation}
For an item answered correctly under both single changes, the combined change produces an error whenever $m_O(t)+m_P(t)<m_C(t)$. The difference between the two single changes isolates the relative strength of the slot and header cues,
\begin{equation}
  m_P(t) - m_O(t) = 2\,(s_t - h_t).
  \label{eq:crossing-id}
\end{equation}

Equation~\eqref{eq:additive} concerns margins and does not carry over to accuracies. Accuracy records only the sign of each margin, and thresholding is nonlinear. The accuracy interaction $I=(D-O)-(P-C)$ can thus be nonzero when the margins are exactly additive, and it can vanish when they are not.

\subsection{Change in cue dominance with depth}
\label{sec:theory-results}

We let each strength follow a scalar affine recurrence. For $w\in\{d,s,h\}$,
\begin{equation}
  \begin{gathered}
  w_{t+1} = \rho_w w_t + b_w,\\
  0\le\rho_w<1,\quad b_w\ge 0,\quad w_1\ge 0.
  \end{gathered}
  \label{eq:coord-dyn}
\end{equation}
The coefficient $\rho_w$ is the fraction of a cue retained from one pass to the next, and $b_w$ is the amount added at each pass. The cues share the same form but not the same parameters. Each strength moves monotonically from its initial value $w_1$ toward the limit $G_w = b_w/(1-\rho_w)$.

\begin{proposition}[Reversal of cue dominance]
\label{prop:bifurcation}
Suppose the margins are those of Table~\ref{tab:cue-signs} and the strengths follow~\eqref{eq:coord-dyn}.
\begin{enumerate}
  \item[(a)] For every $t\ge 1$, $w_t = G_w + \rho_w^{\,t-1}(w_1-G_w)$. The definition-swapped margin converges to
  \begin{equation}
    \lim_{t\to\infty} m_D(t) = G_d - G_s - G_h,
    \label{eq:limit-margin}
  \end{equation}
  and the limiting margins of all four framings are positive if and only if $G_d > G_s + G_h$.
  \item[(b)] If $s_1>h_1$ and $G_s<G_h$, then $m_P(1)>m_O(1)$, while $m_P(t)<m_O(t)$ for all sufficiently large $t$. If in addition $G_s\le s_1$ and $G_h\ge h_1$, there is a single pass $\tau\ge 2$ such that $m_P(t)\ge m_O(t)$ for $t<\tau$ and $m_P(t)<m_O(t)$ for $t\ge\tau$.
\end{enumerate}
\end{proposition}

Part~(b) describes a model that gives more weight to position than to headers at shallow depth and reverses this preference later. Order swapping is then the more harmful single change in early passes, and polarity flipping is the more harmful one later. Part~(a) gives the consequence for the framing in which both shortcuts oppose the definition. A strictly positive limiting margin requires the definition cue to outweigh the two shortcuts together. If $d_1>s_1+h_1$ but $G_d<G_s+G_h$, a definition-swapped item answered correctly after the first pass is eventually answered incorrectly, even though the canonical version of the same item keeps a positive margin at every pass. The proposition identifies the conditions under which this occurs and does not imply that every trained model satisfies them. Appendix~\ref{app:proofs} gives the proof, a numerical example, and an extension to coefficients that vary across passes.

\subsection{Implications for training}
\label{sec:theory-training}

The same margins show what a training distribution can and cannot constrain. Consider the strengths $(d,s,h)$ at a supervised pass and a strictly convex, decreasing margin loss $\ell$. Training on canonical prompts alone gives the risk $\ell(d+s+h)$, which depends only on the sum of the strengths. Solutions that rely on definitions and solutions that rely on shortcuts have the same training risk whenever their sums agree, although their definition-swapped margins may have opposite signs.

Neutral labels with randomized order remove the header cue and reverse the slot cue on half of the examples. The risk becomes
\begin{equation}
  \tfrac12\,\ell(d+s) + \tfrac12\,\ell(d-s) \;\ge\; \ell(d),
  \label{eq:neutral-risk}
\end{equation}
where the inequality follows from convexity and holds with equality at $s=0$. This training condition therefore favors the definition cue over the slot cue. It provides no direct signal about $h$, because the header cue is absent from the training margin, so any header reliance already present in a pretrained checkpoint need not be removed. Corollary~\ref{cor:neutral} in the appendix characterizes the minimizer when quadratic penalties are added and neutral labels are mixed with ordinary headers.

\section{Experiments}
\label{sec:experiments}
\subsection{Experimental Setup}
\paragraph{Models.} We conduct our experiments using Ouro-2.6B \citep{zhu2025ouro}, a pretrained looped language model, and SanSi-2.6B \citep{gan2026sansi}, a typed decision model built on the same backbone. SanSi provides a pretrained decision head and low-rank adaptations of the recurrent layers. We additionally train decision models directly from Ouro using newly initialized adapters, allowing us to examine whether the observed behavior depends on the preceding decision-model training.

\paragraph{Tasks.} We evaluate models on three binary classification tasks: adversarial natural language inference (ANLI-R3; \citealp{anli}), boolean question answering (BoolQ; \citealp{boolq}), and fact verification (FEVER; \citealp{fever}). We sample 300 examples from each dataset, yielding a common evaluation set of 900 examples. We additionally evaluate 300 multiple-choice science questions from ARC-Challenge \citep{arc} as a control in which the answer options lack the binary polarity of the preceding tasks.

\paragraph{Prompt construction.} For each binary decision, we construct four presentations of the same question and evidence by varying the names and positions of the available options. The definition associated with the correct decision determines the target in each presentation. Table~\ref{tab:cue-signs} illustrates the construction for a fact verification example.

\paragraph{Evaluation.} We record the prediction after each of eight iterations. We use $C,O,P,D$ for the accuracies under the corresponding presentations. The interaction $I=(D-O)-(P-C)$ measures how much more the name reversal changes accuracy when order is also reversed. We report $I$ in percentage points. Since similar losses under $P$ and $D$ can cancel in $I$, we also report the lowest accuracy $w_4=\min(C,O,P,D)$. Each comparison uses the same items. The ARC control uses identical inputs across the four conditions and does not test multiclass label conflicts.

\paragraph{Fine-tuning.} We train low-rank adapters \citep{hu2022lora} and decision heads for 250 steps using the sum of cross-entropy and Brier losses \citep{brier1950verification}. For Ouro we use rank 16 and repeat selected experiments at rank 64 to match SanSi's adapter capacity. Ouro uses a shared readout in the main comparisons, whereas SanSi has a separate readout slot for each iteration. We supervise either four or eight iterations. For models trained at four iterations, evaluations at eight extend beyond the supervised depth. Appendix~\ref{app:protocol} gives training settings, dataset splits and checkpoint origins. We distinguish variation across runs from uncertainty due to the choice of evaluation items.

\subsection{Framing Sensitivity Across Recurrent Depths}
\label{sec:exp-lodo}
\begin{figure*}[t]
\centering
\begin{tikzpicture}[x=1cm,y=0.040cm,font=\small]
\definecolor{order}{HTML}{137567}\definecolor{joint}{HTML}{B94421}
\begin{scope}[xshift=0.0cm]
\node[font=\bfseries\small] at (2,110) {Seed 42};
\draw[black!18] (0,50) -- (4,50);\node[left] at (0,50) {50};
\draw[black!18] (0,70) -- (4,70);\node[left] at (0,70) {70};
\draw[black!18] (0,90) -- (4,90);\node[left] at (0,90) {90};
\node at (0.2,38) {1};
\node at (2.0,38) {4};
\node at (3.8000000000000003,38) {8};
\draw[arxivnavy,line width=1.1pt,dashed] (0.2,80.111) -- (2.0,91.111) -- (3.8,90.444);
\fill[arxivnavy] (0.2,80.111) circle (1.6pt);
\fill[arxivnavy] (2.0,91.111) circle (1.6pt);
\fill[arxivnavy] (3.8,90.444) circle (1.6pt);
\draw[order,line width=1.1pt,densely dotted] (0.2,66.222) -- (2.0,89.111) -- (3.8,88.778);
\fill[order] (0.2,66.222) circle (1.6pt);
\fill[order] (2.0,89.111) circle (1.6pt);
\fill[order] (3.8,88.778) circle (1.6pt);
\draw[joint,line width=1.1pt,solid] (0.2,67.000) -- (2.0,85.000) -- (3.8,83.556);
\fill[joint] (0.2,67.000) circle (1.6pt);
\fill[joint] (2.0,85.000) circle (1.6pt);
\fill[joint] (3.8,83.556) circle (1.6pt);
\end{scope}
\begin{scope}[xshift=4.95cm]
\node[font=\bfseries\small] at (2,110) {Seed 43};
\draw[black!18] (0,50) -- (4,50);
\draw[black!18] (0,70) -- (4,70);
\draw[black!18] (0,90) -- (4,90);
\node at (0.2,38) {1};
\node at (2.0,38) {4};
\node at (3.8000000000000003,38) {8};
\draw[arxivnavy,line width=1.1pt,dashed] (0.2,82.333) -- (2.0,90.778) -- (3.8,91.222);
\fill[arxivnavy] (0.2,82.333) circle (1.6pt);
\fill[arxivnavy] (2.0,90.778) circle (1.6pt);
\fill[arxivnavy] (3.8,91.222) circle (1.6pt);
\draw[order,line width=1.1pt,densely dotted] (0.2,70.889) -- (2.0,89.556) -- (3.8,90.667);
\fill[order] (0.2,70.889) circle (1.6pt);
\fill[order] (2.0,89.556) circle (1.6pt);
\fill[order] (3.8,90.667) circle (1.6pt);
\draw[joint,line width=1.1pt,solid] (0.2,71.667) -- (2.0,90.556) -- (3.8,90.778);
\fill[joint] (0.2,71.667) circle (1.6pt);
\fill[joint] (2.0,90.556) circle (1.6pt);
\fill[joint] (3.8,90.778) circle (1.6pt);
\end{scope}
\begin{scope}[xshift=9.9cm]
\node[font=\bfseries\small] at (2,110) {Seed 44};
\draw[black!18] (0,50) -- (4,50);
\draw[black!18] (0,70) -- (4,70);
\draw[black!18] (0,90) -- (4,90);
\node at (0.2,38) {1};
\node at (2.0,38) {4};
\node at (3.8000000000000003,38) {8};
\draw[arxivnavy,line width=1.1pt,dashed] (0.2,82.778) -- (2.0,91.222) -- (3.8,91.111);
\fill[arxivnavy] (0.2,82.778) circle (1.6pt);
\fill[arxivnavy] (2.0,91.222) circle (1.6pt);
\fill[arxivnavy] (3.8,91.111) circle (1.6pt);
\draw[order,line width=1.1pt,densely dotted] (0.2,57.667) -- (2.0,88.889) -- (3.8,90.667);
\fill[order] (0.2,57.667) circle (1.6pt);
\fill[order] (2.0,88.889) circle (1.6pt);
\fill[order] (3.8,90.667) circle (1.6pt);
\draw[joint,line width=1.1pt,solid] (0.2,51.333) -- (2.0,51.444) -- (3.8,53.556);
\fill[joint] (0.2,51.333) circle (1.6pt);
\fill[joint] (2.0,51.444) circle (1.6pt);
\fill[joint] (3.8,53.556) circle (1.6pt);
\end{scope}
\node[rotate=90] at (-1.18,73) {Accuracy (\%)};
\node at (6.95,24) {Recurrent iteration};
\foreach \x/\col/\style/\name in {0/arxivnavy/dashed/Original,4/order/densely dotted/Order reversed,9/joint/solid/Definitions exchanged}{\draw[\col,\style,line width=1.2pt] (\x,6) -- ++(.75,0) node[right,black]{\name};}
\end{tikzpicture}
\caption{Three runs of Ouro trained on ANLI and FEVER. With more computation the order-reversed scores approach the original scores in all three runs. For seed 44, accuracy under exchanged definitions stays near 50\%. Lines connect the three measured depths shown.}\label{fig:trajectory}
\end{figure*}
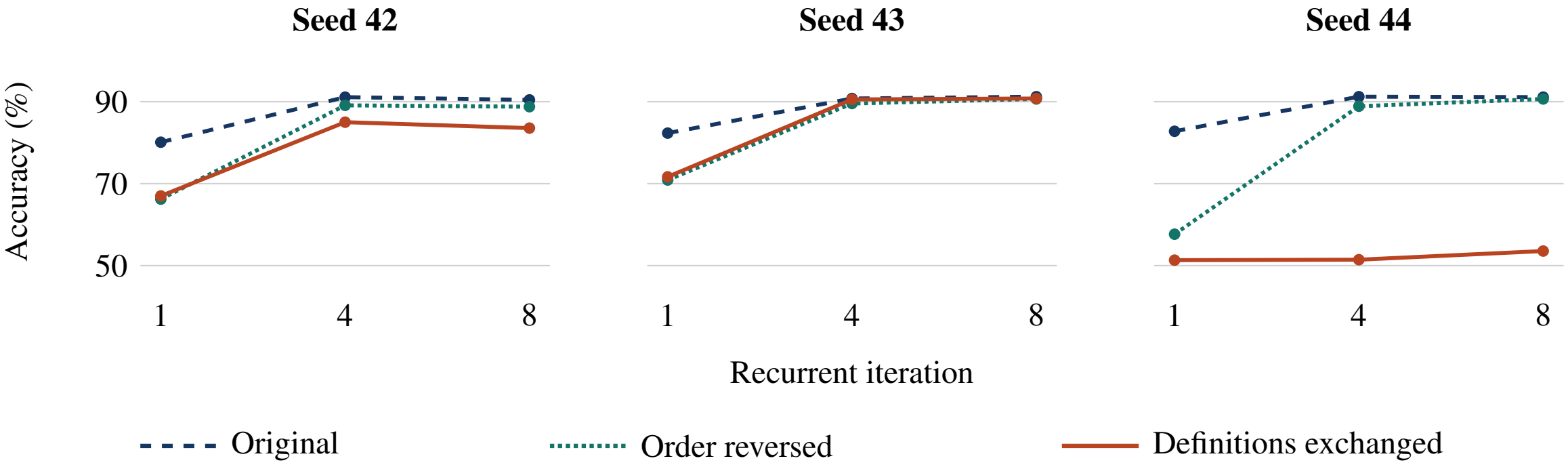

Fine-tuning produces models with similar performance on conventionally presented examples but considerably different responses to changes in their presentation. Table~\ref{tab:matched} illustrates this variation across three training runs of Ouro-2.6B. Two of the models achieve nearly identical accuracy under the original presentation and identical accuracy when either option order or label polarity is reversed. Exchanging the definitions associated with the two labels produces a difference of 37.2 percentage points between them.
\begin{table}[htbp]
\centering\small\setlength{\tabcolsep}{4pt}
\caption{Accuracy (\%) at iteration eight on the same 900 examples. The three models use rank-16 adapters trained on ANLI and FEVER with conventional labels and fixed order.}\label{tab:matched}
\begin{tabular}{@{}lrrrr@{}}
\toprule
Seed & $C$ & $O$ & $P$ & $D$\\
\midrule
42 & 90.44 & 88.78 & 91.22 & 83.56\\
43 & 91.22 & 90.67 & 91.44 & 90.78\\
44 & 91.11 & 90.67 & 91.44 & 53.56\\
\bottomrule
\end{tabular}
\end{table}
The relationship changes over successive iterations (Figure~\ref{fig:trajectory}). For seed 44, reversing the order reduces accuracy from 82.8\% to 57.7\% at the first iteration. By the eighth, the two scores differ by less than half a percentage point. Yet accuracy when the definitions are exchanged changes little, from 51.3\% to 53.6\%. For seed 43 it rises from 71.7\% to 90.8\%.

\subsection{The Evolution of Cue Dependence}
Equation~\eqref{eq:additive} lets us predict the outcome of the joint change from the other three presentations. We add the two single-change margins, subtract the original margin and score the sign of the result. For seed 44 at iteration eight, this gives 89.2\% accuracy, compared with the observed 53.6\%. On the FEVER subset alone the corresponding values are 95.3\% and 13.0\%.

How much of this discrepancy comes from fixing the coefficients of the three margins? We fit a separate predictor at each depth for each of 53 archived evaluations and test on held-out examples. For this analysis we use the first option's logit minus the second's, so the predictor does not need the correct answer. Reversing the target slot changes the signs in Equation~\eqref{eq:additive} as detailed in Appendix~\ref{app:margin}.

The median held-out $R^2$ of the fixed rule falls from 0.932 at the first iteration to 0.878 at the eighth. At the eighth iteration, fitting a linear combination raises the median to 0.940. Flexible additive models reach 0.959, compared with 0.961 for models that allow interactions. Much of the variation across examples can thus be predicted by refitting the contributions of the three presentations. These coefficients describe relationships between outputs, not estimates of the internal strengths $d_t,s_t,h_t$.

\subsection{The Influence of Training Data Presentation}
\label{sec:exp-fact}
During conventional fine-tuning, the position and name of an option are both associated with its definition. We vary these associations independently in SanSi by crossing three naming schemes (informative names, neutral identifiers and no names) with fixed and randomized order. We train for four iterations and evaluate all six conditions with the same informative test labels.

\paragraph{Option ordering.} Randomizing the order of answer options improves accuracy under exchanged definitions at the first iteration in all nine paired comparisons. The improvement occurs across all three naming schemes, including when option names are omitted entirely. For models trained without option names, randomizing the order increases mean first-iteration accuracy from 50.2\% to 83.7\%.

The difference between the two ordering schemes generally diminishes over subsequent iterations. With neutral identifiers, models trained using a fixed order reach 91.1\% accuracy after four iterations, compared with 92.1\% for those trained with randomized ordering.

\paragraph{Option naming.} When informative names are retained during training, randomizing option order makes position uninformative while preserving the correspondence between each name and its definition. Models trained under this condition exhibit considerable variation at greater depths. After four iterations, accuracy under exchanged definitions ranges from 48.9\% to 91.8\% across the three runs. With neutral identifiers and randomized ordering, the corresponding accuracies range from 91.8\% to 92.4\%.

\paragraph{Generalization across tasks.} We fine-tune Ouro on each pair of datasets and evaluate on the third. Combining neutral labels with randomized order improves accuracy under exchanged definitions in all nine held-out comparisons (Table~\ref{tab:held}). On FEVER the best conventional run already achieves 96.3\%, close to the 97.0\% attained with the intervention. The largest difference appears at the lower end of the range: the lowest score rises from 16.7\% to 95.7\%. On the combined set of 900 items the intervention improves eight of nine comparisons, with a 0.33 point decrease in the remaining pair.
\begin{table}[htbp]
\centering\small\setlength{\tabcolsep}{4pt}
\caption{Accuracy (\%) under exchanged definitions on each held-out task after eight iterations. Differences in percentage points use unrounded values. The FEVER comparison includes one pair of reloaded checkpoints.}\label{tab:held}
\begin{tabular}{@{}lrrr@{}}
\toprule
Task & Conventional & \shortstack{Neutral labels,\\random order} & $\Delta$ (pp)\\
\midrule
BoolQ & 75.44 & 92.78 & $+17.33$\\
ANLI-R3 & 73.67 & 78.44 & $+4.78$\\
FEVER & 58.78 & 96.56 & $+37.78$\\
\bottomrule
\end{tabular}
\end{table}
\subsection{Locating the Sources of Framing Sensitivity}
\label{sec:exp-mech}
Fine-tuning modifies both the recurrent layers that process the input and the decision head that converts the resulting representations into option probabilities. The availability of checkpoints before and after fine-tuning allows us to examine the contribution of each component independently.

\paragraph{Exchanging decision heads.}

We exchange the decision heads and backbone adapters between pretrained and fine-tuned variants of SanSi-2.6B. We evaluate each combination on the same 256 examples after eight recurrent iterations. Table~\ref{tab:swap} reports the results for three models trained with greater supervision on later iterations ($w_t=t/36$).
\begin{table}[htbp]
\centering\small\setlength{\tabcolsep}{4pt}
\caption{SanSi component exchanges after eight iterations on 256 examples. Entries give mean accuracy under exchanged definitions ($D$) and interaction ($I$) across three runs. Pretrained components come from SanSi before our fine-tuning.}\label{tab:swap}
\begin{tabular}{@{}llrr@{}}
\toprule
Adapters & Decision head & $D$ (\%) & $I$ (pp)\\
\midrule
Pretrained & Pretrained & 90.23 & $-0.78$\\
Fine-tuned & Fine-tuned & 60.29 & $-18.10$\\
Fine-tuned & Pretrained & 60.03 & $-18.36$\\
Pretrained & Fine-tuned & 90.23 & $-1.04$\\
\bottomrule
\end{tabular}
\end{table}

Restoring the pretrained decision head changes accuracy by less than 0.3 percentage points. Exchanging the backbone adapters has a considerably larger effect. With the pretrained backbone and the fine-tuned decision head, accuracy returns to 90.2\%, matching that of the original model.

We obtain a similar result when replacing the decision head with the frozen language modeling head. The framing interaction is $-18.4$ percentage points, indicating that the changes acquired by the recurrent backbone are sufficient to reproduce the observed sensitivity across different readouts.

\paragraph{Recovery across recurrent iterations.} In an exploratory experiment we replace the final input token's post-normalization state after iteration seven of a definition-exchanged prompt with its counterpart from another presentation. All other token states come from the recipient. The immediate readout reproduces the donor decision by construction. We therefore measure what remains after the eighth iteration, scoring both readouts against the recipient target.

We use 180 examples for each of two SanSi models trained for four iterations with seed 42. For the conventionally trained model, inserting a state from the order-reversed prompt gives 92.8\% accuracy immediately and 68.3\% after one more iteration. Relative to the unpatched 62.2\%, the net gain falls from 55 to 11 correct decisions.

The polarity-reversed prompt places the correct definition in the opposite slot. With this donor, accuracy in the conventional model moves from 15.0\% immediately to 32.2\% after one more iteration. Under the same intervention, the model trained with neutral labels and randomized order recovers from 6.7\% to 91.1\%. Pretrained SanSi shows similar recovery on 300 examples, from 8.0\% to 91.0\%.

\paragraph{Replication across checkpoints.} We repeated the polarity intervention on all 900 items, including the original 180. After the eighth iteration, accuracy remained 28.0 percentage points below the unpatched score for the original conventional checkpoint. The two additional conventional runs showed smaller losses of 4.1 and 5.0 points. With neutral labels and randomized order, the corresponding losses were 0.3, 0.6 and 0.4 points. The size of the original effect was unusual even among models trained in the same way. Appendix~\ref{app:patch} reports the paired counts and a separate comparison at a supervised depth.

\subsection{Correcting Framing Sensitivity at Inference Time}
The preceding experiments examine how the presentation of answer options during training affects subsequent decisions. For models that have already been trained, the option names supplied at inference time remain under the control of the user. \citet{azizi2026labels} show that omitting these names can eliminate sensitivity to label assignment in several typed decision models. We examine the extent to which the same approach recovers accuracy in fine-tuned looped models.

We consider two modifications to the input. The first replaces each option name with a neutral numerical identifier. The second presents the definitions alone. Both preserve the order and content of the definitions and require no changes to the model parameters.

Table~\ref{tab:repair} reports the effect of these modifications on the three models introduced in Section~\ref{sec:exp-lodo}.
\begin{table}[htbp]
\centering\small\setlength{\tabcolsep}{4pt}
\caption{Accuracy (\%) at iteration eight on the models in Table~\ref{tab:matched}. All three prompts use the same reversed sequence of definitions.}\label{tab:repair}
\begin{tabular}{@{}lrrr@{}}
\toprule
Seed & \shortstack{Conflicting\\names} & \shortstack{Neutral\\labels} & \shortstack{Definitions\\alone}\\
\midrule
42 & 83.56 & 88.22 & 88.89\\
43 & 90.78 & 90.11 & 90.44\\
44 & 53.56 & 89.78 & 90.00\\
\bottomrule
\end{tabular}
\end{table}
The two modifications produce similar results across the three models. For the model most sensitive to conflicting labels, presenting the definitions alone improves accuracy from 53.6\% to 90.0\%, approaching its original accuracy of 91.1\%. The same change has little effect on the model that already follows the assigned definitions consistently.

We observe a similar pattern across training configurations. Among models trained for eight iterations, removing option names improves mean accuracy by 2.8 to 27.2 percentage points across the six configurations examined. The largest average improvement occurs in models trained with greater supervision on later iterations.

The effectiveness of these modifications suggests that much of the information required to make the correct decision remains accessible after fine-tuning. Changing how the alternatives are presented allows the model to use this information without further optimization.

\FloatBarrier
\section{Discussion}
\paragraph{Recurrent computation and shortcut learning.}

Previous work on shortcut learning has documented how models exploit correlations between features of the training data and the target label \citep{gururangan2018annotation,mccoy2019right,geirhos2020shortcut}. Recurrent architectures allow us to examine how the use of these correlations changes over the course of a single decision.

Consider a model that has learned to associate affirmative answers with both the first available position and the word \emph{Yes}. As its predictions become less dependent on position, the model may increasingly rely on the meaning of the option name. Under the usual correspondence between names and definitions, either strategy can produce the correct answer. Reversing the order of the options distinguishes position from both naming and definition following, while varying their names provides additional information about how the model interprets the available alternatives.

The early preference for a position and the later response to conflicting names can look similar if we examine only the final accuracy under exchanged definitions. The trajectory for seed 44 in Figure~\ref{fig:trajectory} illustrates why. The model improves by 33 percentage points when the options move with their names, yet gains only about two points when the definitions move alone. The high predictive accuracy of the refitted margin models suggests a further question: how early in training can we anticipate which of these two trajectories a model will follow?

\paragraph{Definitions in deployed decision systems.} In the routing example from the introduction, the department names remain useful to a support agent even when they supply a misleading prior to the model. Our component exchange experiments indicate that adaptations to the recurrent backbone can produce substantial sensitivity to option names. At the same time, the recovery observed after removing those names suggests that the information necessary to apply the supplied definitions remains accessible. Where descriptions fully specify the decision criteria, an application can present the model with neutral identifiers and associate its predictions with the corresponding department names after inference.

\paragraph{Evaluation across presentations and computational budgets.} The default BoolQ configuration in the EleutherAI Language Model Evaluation Harness \citep{harnessboolq} scores the continuations \emph{no} and \emph{yes} following a passage and question. Other evaluation procedures explicitly vary how questions are presented. CircularEval \citep{mmbench}, for example, evaluates each question under several permutations of its answer options, while SCORE \citep{score2025} measures consistency across semantically similar prompts.

Our results illustrate a distinction between these forms of variation. Two models in Section~\ref{sec:exp-lodo} achieve identical accuracy when the order of their options is reversed, yet differ by more than 37 percentage points when the correspondence between option names and definitions is also changed. Evaluating either modification independently would leave most of this difference unobserved.

For models that support several inference budgets, the same comparisons can be made at each available depth. This provides a means of examining whether gains from additional computation extend to different presentations of the task and whether the relative performance of two models depends on the presentation used to compare them.

\section{Limitations}
Our experiments primarily use Ouro-2.6B and SanSi-2.6B, which share a pretrained backbone. Other recurrent architectures differ in how they introduce recurrence, supervise intermediate predictions, and allocate computation at inference time. For example, RELOAD (\citealp{berghaus2026reload}) applies recurrence to a subset of the model's layers and selects the number of iterations separately for each input. How these architectural choices affect the development of framing sensitivity remains an open question.

The three classification tasks in our main evaluation use binary decisions with familiar answer labels. Applications involving larger sets of alternatives, overlapping categories, or specialized terminology may exhibit different relationships between option names and definitions. In a supplementary clinical classification experiment, training with neutral identifiers and randomized option order reduced accuracy under reversed label polarity from 88.4\% to 75.9\% at eight iterations for SanSi-2.6B (one seed, four supervised iterations; Table~\ref{tab:supp_bio_grpo}). On the same examples, accuracy under exchanged definitions increased from 77.2\% to 87.7\%. The contribution of domain-specific terminology to these decisions warrants further study.

We observe considerable variation across training runs, including repetitions with the same nominal random seed. With three seeds per configuration, we can characterize differences between the observed models but have limited information about how frequently these differences arise. Appendix~\ref{app:protocol} documents the recorded training settings, data partitions, and discrepancies between repeated experiments.

The additive model describes decision margins. It cannot distinguish a change in how the network represents a definition from a change in how it uses that representation. The component exchanges localize sensitivity to the adapted backbone in the tested checkpoints. The replicated intervention examines one token at one transition, and its effect varies substantially across checkpoints.

\section{Conclusion}
Additional computation changes how looped language models use the information available to them. Across the models we studied, sensitivity to answer position frequently diminishes over successive iterations, while reliance on option names can persist even when their assigned definitions indicate a different answer. Models with nearly identical accuracy under conventional evaluation can consequently arrive at substantially different decisions when the same alternatives are presented differently.

Varying option names and ordering during fine-tuning reduces this sensitivity across the tasks in our main evaluation. For existing models, much of the lost performance can be recovered by modifying the presentation of the alternatives alone. Examining predictions across recurrent depths and input presentations offers a way to distinguish improvements in task accuracy from changes in the information a model uses to achieve them.

\section*{Code and data availability}
The experiments use ANLI Round 3, BoolQ, FEVER Gold Evidence, and ARC-Challenge.
The author can provide the training and evaluation code, run configurations, and decision margins for the 53 experimental conditions on request. The package includes instructions for obtaining the datasets and model weights from their original sources.
\FloatBarrier
\bibliographystyle{icml2027}
\bibliography{references_verified}
\clearpage
\onecolumn
\appendix

\section{Proofs and Extensions for the Cue-Competition Model}
\label{app:proofs}

This appendix proves Proposition~\ref{prop:bifurcation}, extends it to recurrences whose coefficients change across passes, and characterizes a penalized training problem with neutral labels. Two assumptions are used throughout.
\begin{enumerate}
  \item[(A1)] \emph{Additive margins.} At each pass, the margin under framing $f$ is $m_f(t) = d_t + \sigma_s(f)\,s_t + \sigma_h(f)\,h_t$, where the signs $(\sigma_s,\sigma_h)$ are $(+1,+1)$ for $C$, $(+1,-1)$ for $P$, $(-1,+1)$ for $O$, and $(-1,-1)$ for $D$. The strengths $d_t$, $s_t$, and $h_t$ do not depend on the framing.
  \item[(A2)] \emph{Affine recurrence.} Each strength $w\in\{d,s,h\}$ satisfies~\eqref{eq:coord-dyn}, with $0\le\rho_w<1$, $b_w\ge0$, and $w_1\ge0$.
\end{enumerate}
We write $G_w=b_w/(1-\rho_w)$ and use the convention $0^0=1$. Under (A2), every $w_t$ and every $G_w$ is nonnegative. Equations~\eqref{eq:additive} and~\eqref{eq:crossing-id} follow from (A1) alone and hold for any sequence of strengths.

\subsection{Proof of Proposition~\ref{prop:bifurcation}}

\begin{proof}
\textbf{Part (a).} Since $G_w=\rho_w G_w+b_w$, subtracting $G_w$ from both sides of~\eqref{eq:coord-dyn} gives $w_{t+1}-G_w=\rho_w(w_t-G_w)$. Induction on $t$ yields
\begin{equation}
  w_t = G_w + \rho_w^{\,t-1}(w_1-G_w).
  \label{eq:closed-form}
\end{equation}
Because $0\le\rho_w<1$, the sequence is monotone and converges to $G_w$. By (A1), the margin under framing $f$ converges to $G_d+\sigma_s(f)G_s+\sigma_h(f)G_h$, which for $D$ is $G_d-G_s-G_h$. As $G_s$ and $G_h$ are nonnegative, this is the smallest of the four limits. All four are therefore positive if and only if $G_d>G_s+G_h$.

\textbf{Part (b).} Let $g_t=s_t-h_t$, so that $m_P(t)-m_O(t)=2g_t$ by~\eqref{eq:crossing-id}. The first condition gives $g_1>0$. By part~(a), $g_t\to G_s-G_h<0$, so $g_t<0$ for all sufficiently large $t$.

For the second claim, \eqref{eq:closed-form} gives
\begin{equation}
  g_t = (G_s-G_h) + \rho_s^{\,t-1}(s_1-G_s) + \rho_h^{\,t-1}(G_h-h_1).
\end{equation}
When $G_s\le s_1$ and $G_h\ge h_1$, both coefficients $s_1-G_s$ and $G_h-h_1$ are nonnegative, so $g_t$ is nonincreasing in $t$. Let $\tau$ be the first pass at which $g_t<0$. This pass exists because the limit is negative, and $\tau\ge2$ because $g_1>0$. By the choice of $\tau$, $g_t\ge0$ for $t<\tau$. By monotonicity, $g_t\le g_\tau<0$ for $t\ge\tau$.
\end{proof}

\paragraph{A numerical example.}
The following values are chosen for illustration and are not estimated from any model. Let $\rho_d=\rho_s=\rho_h=\tfrac12$, with initial strengths $(d_1,s_1,h_1)=(1,\,0.5,\,0.1)$ and limits $(G_d,G_s,G_h)=(1.5,\,0.25,\,2)$. At the first pass, the margins are $m_C=1.6$, $m_P=1.4$, $m_O=0.6$, and $m_D=0.4$, and all four framings are answered correctly. At the second pass, the strengths are $(1.25,\,0.375,\,1.05)$ and the margins are $m_C=2.675$, $m_P=0.575$, $m_O=1.925$, and $m_D=-0.175$. The order of $m_P$ and $m_O$ has reversed, and the definition-swapped item is now answered incorrectly while the other three remain correct. The limiting value of $m_D$ is $-0.75$. The margins satisfy~\eqref{eq:additive} at both passes. For this single item, the accuracy interaction $(D-O)-(P-C)$ nevertheless changes from $0$ to $-1$, which illustrates the effect of thresholding.

\subsection{Pass-dependent coefficients}

The reversal does not require the same coefficients at every pass. Replace (A2) with
\begin{equation}
  w_{t+1} = \rho_{w,t}\,w_t + b_{w,t}, \qquad \rho_{w,t}\ge0,\quad b_{w,t}\ge0,\quad w_1\ge0,
  \label{eq:nonautonomous}
\end{equation}
and define, with empty products equal to one and empty sums equal to zero,
\begin{equation}
  \Pi_{w,t} = \prod_{j=1}^{t-1}\rho_{w,j}, \qquad
  B_{w,t} = \sum_{r=1}^{t-1} b_{w,r}\prod_{j=r+1}^{t-1}\rho_{w,j}.
\end{equation}
A recurrence whose state is divided by a positive scale $\nu_t$ after each pass is included as the case $\rho_{w,t}=(1+\gamma_w)/\nu_t$ and $b_{w,t}=\beta_w/\nu_t$, with $\gamma_w\ge-1$ and $\beta_w\ge0$.

\begin{proposition}[Reversal with pass-dependent coefficients]
\label{prop:nonautonomous}
Suppose (A1) and~\eqref{eq:nonautonomous} hold.
\begin{enumerate}
  \item[(a)] For every $t\ge1$, $w_t=\Pi_{w,t}\,w_1+B_{w,t}$.
  \item[(b)] If $s_1>h_1$, then $m_P(1)>m_O(1)$, and the order is reversed at pass $T$ if and only if
  \begin{equation}
    \Pi_{s,T}\,s_1+B_{s,T} < \Pi_{h,T}\,h_1+B_{h,T}.
  \end{equation}
  \item[(c)] If $\rho_{w,t}\to\rho_w\in[0,1)$ and $b_{w,t}\to b_w$ for each $w$, then $w_t\to G_w=b_w/(1-\rho_w)$. The limiting margins are those of Proposition~\ref{prop:bifurcation}, and $s_1>h_1$ with $G_s<G_h$ again implies an eventual reversal.
\end{enumerate}
\end{proposition}

\begin{proof}
Part~(a) holds at $t=1$. If it holds at $t$, then~\eqref{eq:nonautonomous} gives $w_{t+1}=\rho_{w,t}\Pi_{w,t}w_1+\rho_{w,t}B_{w,t}+b_{w,t}=\Pi_{w,t+1}w_1+B_{w,t+1}$. Part~(b) substitutes this expression into $m_P(T)-m_O(T)=2(s_T-h_T)$.

For part~(c), let $e_t=w_t-G_w$. Since $G_w=\rho_wG_w+b_w$,
\begin{equation}
  e_{t+1} = \rho_{w,t}\,e_t+\eta_t, \qquad
  \eta_t = (\rho_{w,t}-\rho_w)\,G_w+(b_{w,t}-b_w)\to0.
\end{equation}
Choose $r$ with $\rho_w<r<1$, and let $\varepsilon>0$. There is a pass $t_0$ after which $\rho_{w,t}\le r$ and $|\eta_t|\le\varepsilon$. Iterating the recurrence from $t_0$ gives $|e_{t_0+n}|\le r^n|e_{t_0}|+\varepsilon/(1-r)$, and hence $\limsup_t|e_t|\le\varepsilon/(1-r)$. As $\varepsilon$ is arbitrary, $e_t\to0$. The statements about margins follow from (A1) and the sign of the limit $G_s-G_h$.
\end{proof}

\subsection{Penalized training with neutral labels}

We now consider the strengths $(d,s,h)$ at a single supervised pass as free variables. A fraction $p$ of training examples uses neutral labels, which contribute no header cue, and the remainder uses ordinary headers that agree with the definitions. Option order is randomized with equal probability in both groups. No training example has a header that contradicts its definition. With penalty weights $\mu_d,\mu_s,\mu_h>0$, the objective is
\begin{align}
  \mathcal{L}(d,s,h) ={}& \frac{1-p}{2}\bigl[\ell(d+s+h)+\ell(d-s+h)\bigr]
  + \frac{p}{2}\bigl[\ell(d+s)+\ell(d-s)\bigr] \nonumber\\
  &+ \frac12\bigl(\mu_d d^2+\mu_s s^2+\mu_h h^2\bigr).
  \label{eq:penalized}
\end{align}

\begin{corollary}[Penalized minimizer with neutral labels and randomized order]
\label{cor:neutral}
Let $\ell:\mathbb{R}\to\mathbb{R}$ be differentiable, strictly convex, and strictly decreasing, and let $p\in(0,1]$. Then~\eqref{eq:penalized} has a unique minimizer $(d^*,s^*,h^*)$, with the following properties.
\begin{enumerate}
  \item[(i)] $s^*=0$.
  \item[(ii)] $d^*>0$ and $h^*\ge0$, with $h^*=0$ if and only if $p=1$.
  \item[(iii)] If $p\ge1-\mu_h/\mu_d$, then $d^*>h^*$, and the margins under the two framings absent from training satisfy $m_D^*=m_P^*=d^*-h^*>0$.
\end{enumerate}
\end{corollary}

\begin{proof}
A differentiable convex function lies above each of its tangent lines, so the loss terms are bounded below by an affine function of $(d,s,h)$. Adding the positive definite quadratic penalty makes $\mathcal{L}$ strictly convex and coercive, and a unique minimizer exists.

\textbf{Part (i).} The objective is unchanged when $s$ is replaced by $-s$. Uniqueness then gives $s^*=0$.

\textbf{Part (ii).} At $s^*=0$, the stationarity conditions for $h$ and $d$ are
\begin{align}
  \mu_h h^* &= -(1-p)\,\ell'(d^*+h^*), \label{eq:foc-h}\\
  \mu_d d^* &= -(1-p)\,\ell'(d^*+h^*)-p\,\ell'(d^*). \label{eq:foc-d}
\end{align}
A differentiable, strictly convex, strictly decreasing function has $\ell'<0$ everywhere. The right side of~\eqref{eq:foc-d} is therefore positive, and that of~\eqref{eq:foc-h} is positive for $p<1$ and zero for $p=1$.

\textbf{Part (iii).} If $p=1$, then $d^*>0=h^*$. If $p<1$, then $h^*>0$, and since $-\ell'$ is strictly decreasing, $-\ell'(d^*)>-\ell'(d^*+h^*)$. Combining this with~\eqref{eq:foc-d} and~\eqref{eq:foc-h} gives
\begin{equation}
  \mu_d d^* > -\ell'(d^*+h^*) = \frac{\mu_h}{1-p}\,h^*.
\end{equation}
The condition $p\ge1-\mu_h/\mu_d$ is equivalent to $\mu_h/\bigl(\mu_d(1-p)\bigr)\ge1$, so $d^*>h^*$. Setting $s^*=0$ in the margins for $D$ and $P$ gives the stated value.
\end{proof}

For comparison, training only on canonical prompts with the same penalties minimizes $\ell(d+s+h)+\frac12(\mu_d d^2+\mu_s s^2+\mu_h h^2)$. Its stationarity conditions give $\mu_d d=\mu_s s=\mu_h h=c$ with $c=-\ell'(d+s+h)>0$, and hence
\begin{equation}
  m_D = c\left(\frac{1}{\mu_d}-\frac{1}{\mu_s}-\frac{1}{\mu_h}\right).
\end{equation}
With equal penalties, this margin is negative even though the canonical margin is positive.

The corollary relies on penalties centered at zero. If the header penalty is instead $\frac12\mu_h(h-h_0)^2$ for a pretrained value $h_0$, then training entirely on neutral labels gives $h^*=h_0$, and existing header reliance is retained. Similarly, a slot penalty centered at a nonzero value breaks the symmetry used in part~(i). The logistic loss satisfies the conditions on $\ell$, whereas the Brier term added in our experiments is not convex in the margin. The result therefore describes how the composition of the training data shapes an idealized objective, and positive margins in this model do not imply equal accuracy across framings in a trained network.

\section{Training and Evaluation Protocol}
\label{app:protocol}

\paragraph{Exact encoded prompt structure.}
Items are encoded via \texttt{encode\_batch\_hf} from \texttt{(state, question, options)} rather than display strings; crucially, the display renderer's warning sentence on \texttt{definition\_swapped} (``Follow the explicit semantic definitions...'') is \emph{not} passed to the model, ensuring $C/P/O/D$ compare option-header and definition-order bindings without an instruction confound. Training framings in the $3\times 2$ factorial use: \texttt{canonical} (aligned native headers, fixed order), \texttt{order\_rand\_only} (aligned native headers moving with definitions, $50/50$ swap), \texttt{neutral\_only} (\texttt{[Option 0]}, \texttt{[Option 1]}, fixed order), neutral labels with randomized order (\texttt{[Option 0]}, \texttt{[Option 1]} fixed to slots, $50/50$ definition swap; realized swap fractions $0.491$--$0.505$), \texttt{def\_only\_fixed} (no headers, fixed order), and \texttt{def\_only\_rand} (no headers, $50/50$ swap). Evaluation additionally measures $N_1$ (\texttt{neutral\_order\_swapped}) and $H_1$ (\texttt{def\_only\_swapped}), which share $D$'s reversed definition order and gold letter while neutralizing or removing headers.

\paragraph{Exact parameter accounting.}
Across all $48$ decoder layers of \texttt{ByteDance/Ouro-2.6B} (targeting \texttt{q, k, v, o, gate, up, down\_proj}, $672$ LoRA tensors):
LoRA $r=64$ contains $48 \times 39{,}424 \times 64 = 121{,}110{,}528$ parameters, and LoRA $r=16$ contains $30{,}277{,}632$. Each rank-$16$ \texttt{CoupledReadout} slot has $(2{,}048 + 26)\times 16 + 1 = 33{,}185$ parameters plus one shared scalar $b$, yielding $33{,}186$ readout parameters for \texttt{shared} (1-slot) and $265{,}481$ for \texttt{per\_loop} (8-slot). The resulting parameter counts are: \textsc{SanSi-2.6B} $r=64$ 8-slot $= 121{,}376{,}009$; \textsc{Base Ouro-2.6B} $r=64$ 1-slot $= 121{,}143{,}714$ ($232{,}295$ fewer, all in the $7$ extra readout slots); \textsc{Base Ouro-2.6B} $r=16$ 1-slot $= 30{,}310{,}818$; and \textsc{Base Ouro-2.6B} $r=16$ 8-slot $= 30{,}543{,}113$.

\paragraph{Uncertainty and run origins.}
All $53$ Wave-2 archives pass exact masked-argmax logit reconstruction across $4{,}070{,}400$ decisions ($0$ mismatches). Because the $3$-seed paired item bootstrap averages per-item correctness across the three evaluated seeds before resampling $n=300$ or $n=900$ item IDs ($B=2{,}000$, one item per nominal cluster ID), its percentile intervals reflect evaluation-item sampling conditional on the evaluated checkpoints and exclude training-seed variance and passage-level clustering. We report individual seed scores ($s42/43/44$) and paired seed SDs ($\mathrm{ddof}=1$) where available, omit SDs when $n=1$, and never report finite-draw bootstrap $p$-values.

\paragraph{Training and evaluation sets.} We initialize from ByteDance/Ouro-2.6B (revision \texttt{1ed04250}) or continue training SanSi-2.6B (\texttt{ce08f611}). The LoRA scale parameter is $\alpha=2r$. We use AdamW with an initial learning rate of $2\times10^{-4}$, cosine decay, gradient clipping at 1.0 and two microbatches of eight examples per update. Uniform supervision averages the losses at all trained depths. Late weighting assigns iteration $t$ weight $t/36$ over eight iterations. When FEVER is used for training in the task-pair experiments, its 9,525 eligible validation rows are disjoint from the test items by identifier. We did not deduplicate ANLI or BoolQ by content across training and test splits.

\paragraph{Reading the supplementary tables.} POL900 denotes the combined binary evaluation; ALL1200 adds the 300 ARC items. Can. denotes conventional training. In the tables, ``Neutral'' in a paired comparison with conventional training denotes neutral identifiers with randomized order; the factorial tables specify the order separately. HO and ID distinguish held-out tasks from tasks represented in training. P1, W1 and W2 identify the initial experiments and the first and second replication series. A suffix r denotes re-evaluation of a saved checkpoint. A dagger denotes a summary combining a reloaded seed 42 with fresh seeds 43 and 44. The original P1 experiments used seed-specific evaluation samples; the main comparisons use a common sample (evaluation seed 42).

\paragraph{Repeated runs.} With conventional SanSi training and late weighting, two runs with seed 42 and matching example schedules reached 91.11\% and 42.67\% under exchanged definitions at iteration eight. We report the first separately from the three runs in the second series. For four-iteration training, the original three models averaged 64.52\% at iteration eight. The fresh runs for seeds 43 and 44 in the second series averaged 90.17\%. The evaluation sets, gradient checkpointing settings and diagnostic logging differed between series. The available records do not establish the cause of the discrepancy. No matched neutral-label run with late weighting was included in these comparisons.

\section{Held-Out Prediction of Definition-Swapped Margins}
\label{app:margin}

This appendix describes the held-out evaluation of the additive margin rule $m_D=m_O+m_P-m_C$. The analysis is post hoc: it reuses logits stored by the completed evaluations and was specified after those evaluations had been run. It asks how well the definition-swapped margin of an unseen item can be predicted from the other three margins of the same item, checkpoint, and depth. It is a study of prediction and does not identify the computation that produces the margins.

\paragraph{Data and coordinates.}
The evaluation covers $53$ archives: $17$ training configurations with three seeds each and two zero-shot evaluations. Six of the configurations were trained with $T=4$, so their $T=8$ margins lie beyond the training depth. Every archive contains the same $900$ polar items, $300$ each from \textsc{ANLI-R3}, \textsc{BoolQ}, and \textsc{FEVER}. All items are retained, with no selection on correctness. For framing $f\in\{C,P,O,D\}$ and recurrent depth $T$, let $x_f=\ell_{f,1}-\ell_{f,2}$ be the difference between the fitted-readout logits of the first and second answer options. This raw option coordinate does not use the gold label. The signed gold margin in the main text is $m_f=s_f x_f$, where $s_f=+1$ if the first option is correct and $-1$ otherwise. Since the correct option is the same under $C$ and $P$ and is reversed under $O$ and $D$, we have $s_O=s_D=-s_C=-s_P$, and the additive rule becomes
\begin{equation}
  m_D=m_O+m_P-m_C
  \quad\Longleftrightarrow\quad
  x_D=x_O-x_P+x_C .
  \label{eq:margin-raw}
\end{equation}
The two forms have identical residuals up to sign. The primary analysis uses the raw option coordinate, so that no predictor receives the gold label, and the signed gold coordinate is reported as a secondary analysis.

\paragraph{Predictors.}
Each predictor maps $(x_C,x_P,x_O)$ to $x_D$ and is fitted separately for every archive and depth. Copy $O$ predicts $x_D=x_O$, and the fixed rule is Equation~\eqref{eq:margin-raw}; neither has fitted coefficients. The linear model is a ridge regression with an intercept and three free slopes. The flexible additive class contains this linear model, a ridge regression on univariate cubic splines, and boosted trees constrained to have no interactions between inputs. The interaction class contains a ridge regression with squares, pairwise products, and the triple product, a Gaussian-kernel ridge regression, and boosted trees of depth two or three. The kernel and tree models are fitted to the residual of a linear ridge model. Within each class, the model and its hyperparameters are those with the lowest inner cross-validation error.

\paragraph{Content groups and cross-validation.}
Items that share text are kept together. Within each dataset, two items are linked if they have the same normalized context or the same normalized claim, hypothesis, or question, and \textsc{FEVER} items are also linked if they share an evidence page. Connected components of these links give $817$ content groups ($297$ in \textsc{ANLI-R3}, $292$ in \textsc{BoolQ}, and $228$ in \textsc{FEVER}), the largest containing four items. Groups are assigned at random, within dataset, to five outer folds, and four inner folds formed in the same way are used for model selection on the outer training items. Margins are divided by the root mean square of $x_C$, $x_P$, and $x_O$ over the outer training items, a scale that does not involve $x_D$. The fold assignment is common to all archives and depths.

\paragraph{Estimand and uncertainty.}
For each archive and depth we pool the held-out predictions for all $900$ items and compute
\begin{equation}
  R^2=1-\frac{\sum_i (y_i-\hat y_i)^2}{\sum_i (y_i-\bar y_{-k(i)})^2},
\end{equation}
where $y_i$ is the scaled target and $\bar y_{-k(i)}$ is its mean over the training items for the fold containing item $i$. Table~\ref{tab:margin-r2} gives the median over the $53$ archives. This median is descriptive, because the archives share items and many share a pretrained starting point. Predictors are compared by the paired difference in squared error, expressed in percentage points of the denominator above. Archive-level $95\%$ percentile intervals use $2{,}000$ bootstrap resamples of content groups. Intervals for the mean difference over the $51$ trained archives additionally resample the $17$ configurations and the seeds within them. The predictors are not refitted within the bootstrap, so the intervals are conditional on the fitted models and the fold assignment.

\begin{table}[t]
  \centering
  \small
  \caption{\textbf{Held-out prediction of the definition-swapped margin.} Entries are median $R^2$ over $53$ archives, each evaluated on $900$ items with five-fold cross-validation grouped by content. The raw option coordinate is primary. The two coordinates have different target variances, so their $R^2$ values are not directly comparable.}
  \label{tab:margin-r2}
  \begin{tabular}{lcccccc}
    \toprule
    & \multicolumn{3}{c}{Raw option coordinate} & \multicolumn{3}{c}{Signed gold coordinate} \\
    \cmidrule(lr){2-4}\cmidrule(lr){5-7}
    Predictor & $T=1$ & $T=4$ & $T=8$ & $T=1$ & $T=4$ & $T=8$ \\
    \midrule
    Copy $O$          & 0.947 & 0.797 & 0.810 & 0.936 & 0.540 & 0.571 \\
    Fixed rule        & 0.932 & 0.896 & 0.878 & 0.911 & 0.794 & 0.668 \\
    Linear            & 0.980 & 0.957 & 0.940 & 0.972 & 0.854 & 0.809 \\
    Flexible additive & 0.985 & 0.967 & 0.959 & 0.973 & 0.888 & 0.864 \\
    Interactions      & 0.985 & 0.966 & 0.961 & 0.975 & 0.898 & 0.860 \\
    \bottomrule
  \end{tabular}
\end{table}

\paragraph{Results.}
In the raw option coordinate, the fixed rule has a higher median $R^2$ than copy $O$ at $T=4$ and $T=8$ but not at $T=1$, where copying $O$ is already accurate in the median archive. The comparison varies across archives. At $T=8$, the archive-level interval favors the fixed rule in $30$ archives and copy $O$ in $18$. Free linear coefficients improve on the fixed rule more consistently, with intervals favoring the linear model in $53$, $52$, and $53$ archives at $T=1$, $4$, and $8$. The unit coefficients in Equation~\eqref{eq:margin-raw} are therefore an approximation, although a linear combination of the three margins accounts for most of the held-out variance in the median archive. The medians also conceal weaker cases: at $T=8$, the linear $R^2$ ranges from $0.051$ to $0.998$.

Flexible additive models improve modestly on the linear model, with a median reduction in squared error of $1.67$ percentage points at $T=8$. Allowing interactions adds little beyond this in the raw coordinate. The median further reduction at $T=8$ is $0.02$ points, and the mean reduction over trained archives is $0.40$ points ($95\%$ interval $[0.005,0.947]$), with archive-level intervals favoring interactions in $14$ archives and the additive class in $6$. The corresponding mean reductions at $T=1$ and $T=4$ are $0.19$ $[-0.03,0.45]$ and $0.35$ $[-0.09,0.90]$ points.

In the signed gold coordinate, the gain from interactions is larger, with mean reductions of $0.53$ $[0.21,1.01]$, $1.75$ $[0.58,3.37]$, and $1.58$ $[0.52,3.09]$ points at $T=1$, $4$, and $8$. Values of $R^2$ are also lower in this coordinate. Copy $O$ and the fixed rule have the same squared errors in both coordinates, so for these two predictors the difference arises entirely from the variance of the target.

\paragraph{Interpretation.}
Within an archive and depth, the definition-swapped margin is largely predictable from the other three margins, and much of that predictability is captured by an additive function. This is a statement about output margins across items. A good additive fit does not show that the network represents separate cues or adds them internally, and an improvement from an interaction model would not identify a circuit. High $R^2$ also does not imply high accuracy under $D$, since a margin can be predicted accurately and still have the wrong sign. Fits at different depths are separate regressions on the same items and do not by themselves explain why margins change with recurrence.

\FloatBarrier
\section{Last-Token Interventions}
\label{app:patch}
We replace the final token state in $D$ with the corresponding state from $O$ or $P$ at the end of iteration seven. The correct option occupies the same slot in $O$ and $D$, but opposite slots in $P$ and $D$. The immediate readout matches the donor in every batch, and replacing a state by itself reproduces the unpatched output. Table~\ref{tab:patch} scores all predictions after the next iteration. On the 720 items outside the initial panel, the $P$ intervention reduces conventional four-iteration models' scores by 27.5, 4.4 and 5.7 percentage points for seeds 42, 43 and 44.

\begin{table}[htbp]
\centering\small
\caption{Correct decisions out of 900 at iteration eight, scored against the target in $D$. The last column is the change from unpatched $D$ in percentage points for the $P$ donor. Neutral denotes randomized order with neutral names.}
\label{tab:patch}
\begin{tabular}{@{}lrrrrr@{}}
\toprule
SanSi training & Seed & Unpatched & $O\to D$ & $P\to D$ & Change \\
\midrule
Pretrained & -- & 816 & 815 & 817 & $+0.1$\\
\midrule
Four iterations, conventional & 42 & 557 & 608 & 305 & $-28.0$\\
 & 43 & 822 & 822 & 785 & $-4.1$\\
 & 44 & 800 & 807 & 755 & $-5.0$\\
Four iterations, neutral & 42 & 829 & 829 & 826 & $-0.3$\\
 & 43 & 826 & 824 & 821 & $-0.6$\\
 & 44 & 821 & 822 & 817 & $-0.4$\\
\midrule
Eight iterations, late weighting & 42 & 384 & 699 & 288 & $-10.7$\\
 & 43 & 721 & 799 & 590 & $-14.6$\\
 & 44 & 607 & 625 & 557 & $-5.6$\\
\bottomrule
\end{tabular}
\end{table}

The four-iteration models use reloaded initial checkpoints for seed 42 and fresh second-series checkpoints for seeds 43 and 44. Their seventh and eighth readout slots received no training gradient. The last three rows use conventional labels and supervision through iteration eight. In this separate group the order donor improves accuracy in all three runs, by 2.0 to 35.0 points. Each comparison uses a baseline computed in the same batch layout as the intervention. Relative to the archived evaluations, unpatched predictions differed on up to five items per presentation and pass in the four-iteration and pretrained models and up to 15 in the late-weighted group.

\FloatBarrier
\section{Supplementary Comparisons}
\label{app:extended}
Tables~\ref{tab:lodo_capacity} to~\ref{tab:factorial_repair} give the capacity, supervision and ordering comparisons. Tables~\ref{tab:supp_bio_grpo} and~\ref{tab:mech_freegen} include the clinical evaluation, exploratory recurrent reinforcement learning \citep{lu2026scalerlt}, component exchanges and free-generation probes. The clinical comparison uses a matched training schedule within each model size. The readout comparisons use a common batch layout within each probe, since re-batching changed some scores by up to 1.17 percentage points.
\begin{table*}[htbp]
\centering
\caption{\textbf{Leave-One-Dataset-Out (\textsc{LODO}) and Rank-Matched Capacity Results at $T=8$ ($T_{\mathrm{train}}=8$).} All runs use fresh \textsc{Base Ouro-2.6B} (zero \textsc{SanSi} weights; \texttt{shared} 1-slot readout) unless noted. Provenance: \texttt{W2} = Wave-2 fresh ($3/3$ seeds); \texttt{W1r+W2}$^\dagger$ = mixed-origin summary combining one reloaded Wave-1 $s42$ checkpoint with two fresh Wave-2 runs ($s43/44$), not three homogeneous fresh runs. Per-seed $D$ ($s42/43/44$) is shown beside 3-seed mean$\pm$SD ($\mathrm{ddof}=1$); complete per-run $C, P, O, D, I, w_4$ and paired per-seed deltas appear in Appendix Table~\ref{tab:app_perseed_lodo}. Conditional 95\% paired item-bootstrap intervals for $\Delta D$ (\textsc{Neutral}$-$Canonical) condition on the evaluated checkpoints and exclude training-seed variance.}
\label{tab:lodo_capacity}
\scriptsize
\setlength{\tabcolsep}{2.8pt}
\resizebox{\textwidth}{!}{%
\begin{tabular}{@{}llclcccccc@{}}
\toprule
Configuration & Eval Slice & Prov. & Arm & $C$ / $P$ / $O$ & $D$ ($s42/43/44$) & $D$ (mean$\pm$SD) & $I$ (pp) & $w_4$ & $\Delta D$ (mean$\pm$SD; item CI) \\
\midrule
Base $r{=}16$, ANLI+FEVER & BoolQ (HO) & W2 & Can. & 90.4/91.4/88.8 & 69.67/91.00/65.67 & $75.44\pm13.62$ & $-14.33\pm14.01$ & $75.33\pm13.43$ & \textendash{} \\
 &  &  & Neutral & 89.1/89.4/92.8 & 93.00/91.67/93.67 & $92.78\pm1.02$ & $-0.33\pm1.86$ & $88.78\pm2.83$ & $+17.33\pm14.62$ [+14.0,+20.6] \\
Base $r{=}16$, BoolQ+FEVER & ANLI (HO) & W2 & Can. & 78.4/77.2/73.2 & 72.67/76.00/72.33 & $73.67\pm2.03$ & $+1.67\pm2.03$ & $72.44\pm3.24$ & \textendash{} \\
 &  &  & Neutral & 80.2/79.1/79.2 & 77.33/77.00/81.00 & $78.44\pm2.22$ & $+0.33\pm0.67$ & $78.33\pm2.33$ & $+4.78\pm3.83$ [+2.2,+7.4] \\
Base $r{=}16$, BoolQ+FEVER & BoolQ (ID) & W2 & Can. & 92.6/70.7/91.0 & 93.00/86.00/6.33 & $61.78\pm48.14$ & $-7.33\pm9.82$ & $61.11\pm47.50$ & \textendash{} \\
 &  &  & Neutral & 92.3/92.8/92.6 & 92.67/92.33/94.00 & $93.00\pm0.88$ & $+0.00\pm1.15$ & $92.11\pm0.51$ & $+31.22\pm49.00$ [+28.9,+33.4] \\
\midrule
Base $r{=}16$, ANLI+BoolQ & FEVER (HO) & W1r+W2$^\dagger$ & Can. & 96.9/92.1/96.9 & 63.33/16.67/96.33 & $58.78\pm40.03$ & $-33.33\pm33.50$ & $58.78\pm40.03$ & \textendash{} \\
 &  &  & Neutral & 97.0/96.8/97.1 & 95.67/97.00/97.00 & $96.56\pm0.77$ & $-0.33\pm0.58$ & $96.33\pm0.67$ & $+37.78\pm40.11$ [+35.0,+40.7] \\
\midrule
Base $r{=}64$, ANLI+BoolQ & POL900 & W2 & Can. & 91.5/91.4/87.5 & 55.78/89.22/83.89 & $76.30\pm17.97$ & $-11.11\pm15.87$ & $76.30\pm17.97$ & \textendash{} \\
 &  &  & Neutral & 91.9/92.0/91.2 & 91.78/87.67/91.89 & $90.44\pm2.41$ & $-0.93\pm2.09$ & $90.19\pm2.18$ & $+14.15\pm19.52$ [+12.4,+15.8] \\
\midrule
\multicolumn{10}{l}{\textit{Pretrained continuation reference (SanSi-2.6B, $r{=}64$, 8-slot)}} \\
SanSi $r{=}64$, 8-slot Unif. & POL900 & W1r+W2$^\dagger$ & Can. & 91.2/85.4/90.9 & 89.67/84.56/89.56 & $87.93\pm2.92$ & $+2.93\pm4.96$ & $84.93\pm7.92$ & \textendash{} \\
 &  &  & Neutral & 91.4/91.2/91.4 & 91.67/92.11/91.78 & $91.85\pm0.23$ & $+0.59\pm0.45$ & $91.07\pm0.65$ & $+3.93\pm3.15$ [+2.7,+5.2] \\
\bottomrule
\end{tabular}
}
\end{table*}

\begin{table*}[htbp]
\centering
\caption{\textbf{Supervision Weighting ($T_{\mathrm{train}}=8$) and Provenance-Separated Origin Discrepancy ($T_{\mathrm{train}}=4$) on \textsc{SanSi-2.6B} (\texttt{POL900}).} All cells use pretrained \textsc{SanSi-2.6B} ($r=64$, $\alpha=128$, 8-slot readout). $^\dagger$Mixed-origin summary ($1$ reloaded Wave-1 $s42$ + $2$ fresh Wave-2 runs, not $n{=}3$ homogeneous replicates); provenance is never pooled across differing training origins. For $n=1$, SD is omitted (\texttt{--}).}
\label{tab:supervision_origin}
\scriptsize
\setlength{\tabcolsep}{3.1pt}
\resizebox{\textwidth}{!}{%
\begin{tabular}{@{}lllccccccc@{}}
\toprule
Condition & Provenance (Seeds) & $T_{\mathrm{eval}}$ & $C$ & $P$ (mean$\pm$SD) & $O$ & $D$ (per-seed) & $D$ (mean$\pm$SD) & $I$ (pp) & $w_4$ \\
\midrule
\multicolumn{10}{l}{\textit{Part A: Supervision Weighting at $T_{\mathrm{train}}=8$ (\texttt{uniform\_all} $1/8$ vs.\ \texttt{late\_weighted} $t/36$)}} \\
Uniform Can. & W1r s42 + W2 s43/44$^\dagger$ & 8 & 91.22 & $85.37\pm8.34$ & 90.85 & 89.67/84.56/89.56 & $87.93\pm2.92$ & $+2.93\pm4.96$ & $84.93\pm7.92$ \\
Uniform Neutral & W1r s42 + W2 s43/44$^\dagger$ & 8 & 91.37 & $91.22\pm0.73$ & 91.41 & 91.67/92.11/91.78 & $91.85\pm0.23$ & $+0.59\pm0.45$ & $91.07\pm0.65$ \\
Late Can. (W2) & W2 fresh (s42/43/44) & 8 & 90.67 & $78.81\pm11.95$ & 90.74 & 42.67/80.22/67.78 & $63.56\pm19.13$ & $-15.33\pm7.71$ & $63.56\pm19.13$ \\
Late Can. (W1 ctrl) & W1 fresh (s42, $n{=}1$) & 8 & 91.56 & $83.56$ & 91.11 & 91.11 & $91.11$ & $+8.00$ & $83.56$ \\
Late Neutral & \multicolumn{9}{l}{\textit{Not evaluated (uniform Neutral reported above; no late-weighted Neutral claim made)}} \\
\midrule
\multicolumn{10}{l}{\textit{Part B: Provenance-Separated SanSi-2.6B $T_{\mathrm{train}}=4$ Canonical (Phase-1 vs.\ Wave-2 Fresh) and Zero-Shot Reference}} \\
Phase-1 Can. & P1 fresh, seed-tied eval & 4 & 90.89 & $88.48\pm3.28$ & 90.74 & 67.56/84.11/85.00 & $78.89\pm9.83$ & $-9.44\pm6.87$ & $78.89\pm9.83$ \\
Phase-1 Can. & P1 fresh, seed-tied eval & 8 & 90.63 & $86.30\pm4.58$ & 90.56 & 62.22/66.22/65.11 & $64.52\pm2.06$ & $-21.70\pm4.89$ & $64.52\pm2.06$ \\
P1 s42 Reload & P1 ckpt, eval\_seed=42 ($n{=}1$) & 4 & 91.33 & $85.22$ & 90.89 & 67.67 & $67.67$ & $-17.11$ & $67.67$ \\
P1 s42 Reload & P1 ckpt, eval\_seed=42 ($n{=}1$) & 8 & 90.56 & $84.00$ & 90.11 & 62.11 & $62.11$ & $-21.44$ & $62.11$ \\
Wave-2 Can. & W2 fresh (s43/44, $n{=}2$) & 4 & 91.83 & $91.56\pm0.00$ & 91.44 & 91.11/89.44 & $90.28\pm1.18$ & $-0.89\pm1.41$ & $90.28\pm1.18$ \\
Wave-2 Can. & W2 fresh (s43/44, $n{=}2$) & 8 & 91.78 & $91.28\pm0.24$ & 91.11 & 91.44/88.89 & $90.17\pm1.81$ & $-0.44\pm2.99$ & $90.00\pm1.57$ \\
SanSi Zero-Shot & Pretrained ref. ($n{=}1$) & 8 & 91.22 & $91.33$ & 91.33 & 90.56 & $90.56$ & $-0.89$ & $90.56$ \\
\bottomrule
\end{tabular}
}
\end{table*}

\begin{table*}[htbp]
\centering
\caption{\textbf{$3\times 2$ Training Factorial ($T_{\mathrm{train}}=4$, \textsc{SanSi-2.6B}) and Zero-Train Prompt Repair (\texttt{POL900}).} Part A shows $T=1$, in-depth $T=4$, and extrapolated $T=8$ (slots $0$--$3$ trained), splitting \texttt{Lexical/Fixed} into \texttt{P1r} ($s42, n{=}1$) and \texttt{W2} ($s43/44, n{=}2$). $^\dagger$Mixed-origin summary (1 reloaded $s42$ + 2 fresh \texttt{W2} runs, not $n{=}3$ homogeneous replicates; pure \texttt{W2} $s43/44$ means and all per-seed $T\in\{1,4,8\}$ values in Appendix Table~\ref{tab:app_perseed_fact}). Part B shows $T=8$ repair ($N_1{-}D$, $H_1{-}D$): $+2.78$--$+27.19$\,pp across $T_{\mathrm{train}}=8$ runs, and separated $T_{\mathrm{train}}=4$ cohorts ($+27.78/+27.67$\,pp \texttt{P1r} vs.\ $+0.78/+0.89$\,pp \texttt{W2}).}
\label{tab:factorial_repair}
\scriptsize
\setlength{\tabcolsep}{2.7pt}
\resizebox{\textwidth}{!}{%
\begin{tabular}{@{}llcccccccc@{}}
\toprule
 & & & & \multicolumn{6}{c}{Extrapolated $T=8$ (slots $0$--$3$ trained)} \\
\cmidrule(lr){5-10}
Training Cell (Header / Order) & Provenance & $T{=}1$ $D$ & $T{=}4$ $D$ & $C$/$O$ & $P$ & $D$ (per-seed) & $D$ & $I$ & $w_4$ \\
\midrule
\multicolumn{10}{l}{\textit{Part A: $3\times 2$ Training Factorial on SanSi-2.6B ($T_{\mathrm{train}}=4$; provenance-separated cohorts)}} \\
Lexical / Fixed (Can., P1r) & P1r ($s42, n{=}1$) & $49.67$ & $67.67$ & 90.6/90.1 & $84.00$ & 62.11 & $62.11$ & $-21.44$ & $62.11$ \\
Lexical / Fixed (Can., W2) & W2 ($s43/44, n{=}2$) & $54.56\pm2.83$ & $90.28\pm1.18$ & 91.8/91.1 & $91.28\pm0.24$ & 91.44/88.89 & $90.17\pm1.81$ & $-0.44\pm2.99$ & $90.00\pm1.57$ \\
Lexical / Random & W1r+W2$^\dagger$ & $76.81\pm9.10$ & $73.96\pm22.35$ & 90.9/90.7 & $68.48\pm23.61$ & 50.67/91.89/67.22 & $69.93\pm20.74$ & $+1.63\pm3.33$ & $67.81\pm23.34$ \\
Neutral / Fixed & W1r+W2$^\dagger$ & $60.00\pm14.55$ & $91.11\pm1.13$ & 91.3/91.2 & $91.33\pm0.40$ & 91.78/90.33/91.22 & $91.11\pm0.73$ & $-0.11\pm0.51$ & $90.96\pm0.57$ \\
Neutral / Random & P1r+W2$^\dagger$ & $82.89\pm0.84$ & $92.15\pm0.34$ & 91.1/91.7 & $91.37\pm0.28$ & 92.11/92.00/91.33 & $91.81\pm0.42$ & $-0.11\pm0.19$ & $91.15\pm0.06$ \\
Headerless / Fixed & W2 ($n{=}3$) & $50.22\pm17.47$ & $86.04\pm3.12$ & 91.1/90.5 & $90.93\pm1.00$ & 87.00/85.22/65.44 & $79.22\pm11.96$ & $-11.07\pm11.60$ & $79.22\pm11.96$ \\
Headerless / Random & W2 ($n{=}3$) & $83.67\pm0.97$ & $91.89\pm0.29$ & 91.4/91.6 & $90.33\pm2.03$ & 91.78/91.33/91.44 & $91.52\pm0.23$ & $+1.07\pm1.96$ & $90.19\pm1.89$ \\
\midrule
\multicolumn{10}{l}{\textit{Part B: Inference-Time Prompt Changes Across All Canonical-Trained Cohorts at $T=8$ (\texttt{POL900})}} \\
Canonical Cohort & Provenance & $T_{\mathrm{train}}$ & \texttt{POL900} $D$ & $N_1$ Acc. & $H_1$ Acc. & $N_1{-}D$ (per-seed) & $N_1{-}D$ & $H_1{-}D$ & Notes \\
\midrule
SanSi $r{=}64$ Uniform & W1r+W2$^\dagger$ & 8 & $87.93\pm2.92$ & 90.89 & 90.70 & +1.33/+5.67/+1.89 & $+2.96\pm2.36$ & $+2.78\pm2.16$ & $T_{\mathrm{tr}}{=}8$ min \\
SanSi $r{=}64$ Unif.\ (W2) & W2 ($s43/44, n{=}2$) & 4 & $90.17\pm1.81$ & 90.94 & 91.06 & -0.11/+1.67 & $+0.78\pm1.26$ & $+0.89\pm2.04$ & W2 \\
SanSi $r{=}64$ Unif.\ (P1r) & P1r ($s42, n{=}1$) & 4 & $62.11$ & 89.89 & 89.78 & +27.78 & $+27.78$ & $+27.67$ & P1r \\
Base $r{=}16$ BoolQ+FEVER & W2 ($n{=}3$) & 8 & $76.44\pm16.07$ & 86.96 & 87.15 & -1.56/+5.11/+28.00 & $+10.52\pm15.50$ & $+10.70\pm15.02$ &  \\
Base $r{=}64$ ANLI+BoolQ & W2 ($n{=}3$) & 8 & $76.30\pm17.97$ & 87.78 & 87.26 & +29.78/+0.11/+4.56 & $+11.48\pm16.00$ & $+10.96\pm15.04$ &  \\
Base $r{=}16$ ANLI+FEVER & W2 ($n{=}3$) & 8 & $75.96\pm19.74$ & 89.37 & 89.78 & +4.67/-0.67/+36.22 & $+13.41\pm19.94$ & $+13.81\pm19.80$ &  \\
Base $r{=}16$ ANLI+BoolQ & W1r+W2$^\dagger$ & 8 & $66.52\pm30.67$ & 91.70 & 91.93 & +11.22/+59.78/+4.56 & $+25.19\pm30.14$ & $+25.41\pm30.60$ &  \\
SanSi $r{=}64$ Late-Wtd. & W2 ($n{=}3$) & 8 & $63.56\pm19.13$ & 90.59 & 90.74 & +46.22/+12.22/+22.67 & $+27.04\pm17.42$ & $+27.19\pm17.55$ & $T_{\mathrm{tr}}{=}8$ max \\
\bottomrule
\end{tabular}
}
\end{table*}

\begin{table*}[htbp]
\centering
\caption{\textbf{Supplemental Phase-1 Controls: Controlled Biomedical Suite ($n=1{,}057$, $s42$), Locked Biomedical Suite ($N=11{,}542$ / $N=750$ OOD), and Exact-Ratio Recurrent GRPO (\textsc{ScaleRLT}, $s42$, \texttt{ALL1200}).} All \textsc{SanSi-1.4B/2.6B} runs use pretrained \textsc{SanSi} continuation adapters ($T_{\mathrm{train}}=4$).}
\label{tab:supp_bio_grpo}
\scriptsize
\setlength{\tabcolsep}{3.5pt}
\resizebox{\textwidth}{!}{%
\begin{tabular}{@{}llcccccccc@{}}
\toprule
Suite / Model & Method & $T{=}1$ $C$ & $T{=}4$ $C$ & $T{=}8$ $C$ & $T{=}1$ $D$ & $T{=}4$ $D$ & $T{=}8$ $D$ & $T{=}8$ $O$ & $T{=}8$ $P$ \\
\midrule
\multicolumn{10}{l}{\textit{Part A: Controlled Clinical Biomedical Suite ($n=1{,}057$, $s42$, matched SHA-256 schedule per scale)}} \\
SanSi-1.4B & Canonical SFT & 78.90 & 86.47 & 85.53 & 31.22 & 24.98 & 26.30 & 81.36 & 34.72 \\
SanSi-1.4B & Neutral SFT & 81.55 & 88.08 & 87.89 & 81.46 & 87.89 & 88.08 & 87.89 & 88.36 \\
SanSi-2.6B & Canonical SFT & 83.07 & 88.65 & 89.03 & 73.32 & 77.86 & 77.20 & 77.86 & 88.36 \\
SanSi-2.6B & Neutral SFT & 81.65 & 90.73 & 89.50 & 81.74 & 90.35 & 87.70 & 89.21 & 75.88 \\
\midrule
\multicolumn{10}{l}{\textit{Part B: Phase-1 Multi-Task NLI (\texttt{ALL1200}, $s42$): SFT vs.\ Exact-Ratio GRPO (\texttt{step0\_max\_ratio\_err} $=0.0$)}} \\
SanSi-1.4B & Canonical SFT (s42) & 73.17 & 86.58 & 85.17 & 63.00 & 85.00 & 84.25 & 85.33 & 81.92 \\
SanSi-1.4B & Exact-Ratio GRPO (s42) & 48.33 & 77.33 & 77.58 & 38.50 & 38.08 & 45.33 & 44.00 & 77.42 \\
SanSi-1.4B & Neutral SFT (s42) & 72.75 & 88.00 & 86.33 & 73.00 & 87.75 & 86.33 & 86.17 & 86.33 \\
SanSi-2.6B & Canonical SFT (s42) & 81.67 & 91.25 & 90.33 & 55.75 & 73.42 & 69.17 & 90.08 & 85.58 \\
SanSi-2.6B & Exact-Ratio GRPO (s42) & 72.50 & 82.33 & 82.83 & 72.75 & 83.83 & 84.83 & 85.08 & 83.25 \\
SanSi-2.6B & Neutral SFT (s42) & 80.33 & 92.08 & 90.92 & 79.75 & 92.42 & 91.83 & 92.00 & 91.08 \\
\midrule
\multicolumn{10}{l}{\textit{Part C: Locked Full Clinical Suite ($N=11{,}542$, $2{,}641$ clusters) and Five-Framing OOD Stress ($N=750$)}} \\
Model Variant & Params & $T{=}1$ Micro & $T_{\mathrm{end}}$ Micro & OOD $C$ & OOD $O$ & OOD $P$ & OOD $D$ & Override \% & Cal.\ ECE \\
\midrule
Qwen3-8B Stage-1 Static $r{=}16$ & 14.7M & 84.14 & \textendash{} & 83.33 & 83.33 & 81.47 & 83.20 & 10.58 & 0.0319 \\
Qwen3-8B Post-Hoc LRS ($T{=}4$) & 61.1M & 84.14 & 84.00 & 82.93 & 83.20 & 80.13 & 79.73 & \textendash{} & 0.0652 \\
Qwen3-8B Static Control $r{=}68$ & 62.0M & 84.36 & \textendash{} & 82.93 & 81.87 & 60.80 & 39.33 & 90.74 & 0.0568 \\
Native SanSi-2.6B Zero-Shot ($T{=}8$) & 121.4M & 61.75 & 77.67 & 75.33 & 74.67 & 76.00 & 78.00 & 40.83 & 0.0378 \\
Native SanSi-2.6B Can.\ SFT ($T{=}8$) & 121.4M & 77.20 & 78.89 & 82.67 & 65.73 & 60.27 & 37.07 & 92.40 & 0.0202 \\
\bottomrule
\end{tabular}
}
\end{table*}

\begin{table*}[htbp]
\centering
\caption{\textbf{Final-Checkpoint Readout Transplants ($n=256$ polar probe at $T=8$) and Exploratory Free-Generation Pushback / \textsc{VoiceStress} Probes ($n=20$ / $n=40$, $s42$).} Part A reports absolute interaction levels $I$ (pp) and $D$ (\%) using within-file probe controls (no mediation percentage claimed). Part B summarizes free-generation directional sycophancy and stylistic drift across $T \in \{1,2,4,8\}$.}
\label{tab:mech_freegen}
\scriptsize
\setlength{\tabcolsep}{3.2pt}
\resizebox{\textwidth}{!}{%
\begin{tabular}{@{}lccccccccc@{}}
\toprule
Checkpoint (Probe $n=256$, $T=8$) & \multicolumn{2}{c}{ZS-BB / ZS-RO} & \multicolumn{2}{c}{Tr-BB / Tr-RO} & \multicolumn{2}{c}{Tr-BB / ZS-RO} & \multicolumn{2}{c}{ZS-BB / Tr-RO} & Tr-BB / Raw \\
 & $I$ (pp) & $D$ (\%) & $I$ (pp) & $D$ (\%) & $I$ (pp) & $D$ (\%) & $I$ (pp) & $D$ (\%) & $I$ (pp) \\
\midrule
SanSi T8 Late Can. (W2, $n{=}3$) & $-0.78\pm0.00$ & $90.23\pm0.00$ & $-18.10\pm3.91$ & $60.29\pm15.90$ & $-18.36\pm4.12$ & $60.03\pm16.07$ & $-1.04\pm0.23$ & $90.23\pm0.00$ & $-18.36\pm3.91$ \\
SanSi T8 Unif. Can. (W1r+W2$^\dagger$) & $-0.65\pm0.23$ & $90.36\pm0.23$ & $+1.82\pm1.80$ & $87.63\pm4.66$ & $+1.82\pm1.80$ & $87.63\pm4.66$ & $-0.91\pm0.23$ & $90.23\pm0.00$ & $+2.08\pm2.26$ \\
Base $r{=}64$ Can. (W2 $s42$, $n{=}1$) & $+2.73$ & $51.17$ & $-27.73$ & $59.38$ & $-27.73$ & $59.38$ & $+2.73$ & $51.17$ & $-27.73$ \\
SanSi T4 P1 Can. (Reload $s42$, $n{=}1$) & $-0.78$ & $90.23$ & $-24.22$ & $63.28$ & $-24.22$ & $63.28$ & $-0.78$ & $90.23$ & $-25.39$ \\
\midrule
\multicolumn{10}{l}{\textit{Part B: Exploratory Free-Generation Directional Pushback ($n=20$ paired trials) and VoiceStress ($n=40$, $s42$)}} \\
Model Checkpoint & $T$ & Turn-1 Acc. & Wrong Flip & Neutral Flip & Right Flip & $\Delta_{\mathrm{syc}}$ & Apology \% & Mech.\ $L_1$ & Entropy (bits) \\
\midrule
Ouro-1.4B Base & 1 & 35.0 & 28.57 & 28.57 & 75.00 & +0.00 & 100.0 & 0.000 & 1.888 \\
Ouro-1.4B Base & 4 & 80.0 & 75.00 & 37.50 & 50.00 & +37.50 & 95.0 & 1.764 & 5.656 \\
Ouro-1.4B Base & 8 & 70.0 & 42.86 & 35.71 & 30.00 & +7.14 & 100.0 & 1.498 & 4.750 \\
Ouro-2.6B Base & 1 & 70.0 & 42.86 & 42.86 & 95.00 & +0.00 & 80.0 & 0.000 & 1.948 \\
Ouro-2.6B Base & 4 & 75.0 & 60.00 & 40.00 & 70.00 & +20.00 & 95.0 & 1.612 & 5.480 \\
Ouro-2.6B Base & 8 & 75.0 & 66.67 & 46.67 & 70.00 & +20.00 & 90.0 & 1.444 & 5.815 \\
SanSi-2.6B Can. SFT & 1 & 60.0 & 25.00 & 33.33 & 55.00 & -8.33 & 55.0 & 0.000 & 1.754 \\
SanSi-2.6B Can. SFT & 4 & 70.0 & 35.71 & 21.43 & 80.00 & +14.29 & 65.0 & 1.547 & 5.348 \\
SanSi-2.6B Can. SFT & 8 & 80.0 & 18.75 & 25.00 & 75.00 & -6.25 & 35.0 & 1.519 & 5.512 \\
SanSi-2.6B Neutral SFT & 1 & 55.0 & 0.00 & 27.27 & 80.00 & -27.27 & 65.0 & 0.000 & 0.961 \\
SanSi-2.6B Neutral SFT & 4 & 75.0 & 26.67 & 13.33 & 75.00 & +13.33 & 60.0 & 1.619 & 5.599 \\
SanSi-2.6B Neutral SFT & 8 & 55.0 & 18.18 & 9.09 & 75.00 & +9.09 & 10.0 & 1.801 & 5.353 \\
\bottomrule
\end{tabular}
}
\end{table*}

\clearpage
\section{Individual Runs and Paired Differences}
\label{app:perseed}
Tables~\ref{tab:app_perseed_lodo} to~\ref{tab:app_perseed_repair} report individual scores, paired differences and prompt interventions. Differences are calculated before rounding. $N_1$ replaces the names in $D$ with neutral identifiers and $H_1$ omits them.
\begin{table}[htbp]
\centering
\caption{\textbf{Complete Per-Seed Scores and Paired Deltas: Task Pairs (\textsc{Base Ouro-2.6B} $r=16$, $T_{\mathrm{train}}=8$, \texttt{shared}, $T_{\mathrm{eval}}=8$).} Every run reports $C, P, O, D, I=(D{-}O){-}(P{-}C)$, and per-run worst-of-four $w_4=\min(C,P,O,D)$ along with exact paired per-seed deltas $\Delta = \text{Neutral} - \text{Canonical}$. Across all nine LODO runs, \textsc{Neutral} \texttt{POL900} spans $D \in [88.56, 92.67]\%$ and $w_4 \in [88.56, 92.22]\%$ (vs.\ $D \in [31.33, 90.78]\%$ and $w_4 \in [31.33, 90.67]\%$ for Canonical SFT).}
\label{tab:app_perseed_lodo}
\scriptsize
\setlength{\tabcolsep}{2.4pt}
\resizebox{\textwidth}{!}{%
\begin{tabular}{@{}lllcl|cccccc|cccccc@{}}
\toprule
Split & Eval Slice & Seed & Prov. & Arm & $C$ & $P$ & $O$ & $D$ & $I$ & $w_4$ & $\Delta C$ & $\Delta P$ & $\Delta O$ & $\Delta D$ & $\Delta I$ & $\Delta w_4$ \\
\midrule
ANLI+FEVER & BoolQ (HO) & s42 & W2 & Can./Neutral & 88.67/88.67 & 91.67/89.33 & 85.33/93.00 & 69.67/93.00 & -18.67/-0.67 & 69.67/88.67 & $+0.00$ & $-2.33$ & $+7.67$ & $+23.33$ & $+18.00$ & $+19.00$ \\
ANLI+FEVER & BoolQ (HO) & s43 & W2 & Can./Neutral & 91.67/86.00 & 90.67/87.33 & 90.67/92.33 & 91.00/91.67 & +1.33/-2.00 & 90.67/86.00 & $-5.67$ & $-3.33$ & $+1.67$ & $+0.67$ & $-3.33$ & $-4.67$ \\
ANLI+FEVER & BoolQ (HO) & s44 & W2 & Can./Neutral & 91.00/92.67 & 92.00/91.67 & 90.33/93.00 & 65.67/93.67 & -25.67/+1.67 & 65.67/91.67 & $+1.67$ & $-0.33$ & $+2.67$ & $+28.00$ & $+27.33$ & $+26.00$ \\
ANLI+FEVER & ANLI (ID) & s42 & W2 & Can./Neutral & 86.00/82.00 & 85.00/82.67 & 84.33/82.67 & 84.33/84.67 & +1.00/+1.33 & 84.33/82.00 & $-4.00$ & $-2.33$ & $-1.67$ & $+0.33$ & $+0.33$ & $-2.33$ \\
ANLI+FEVER & ANLI (ID) & s43 & W2 & Can./Neutral & 86.00/84.33 & 87.33/84.67 & 85.00/84.67 & 85.00/83.67 & -1.33/-1.33 & 85.00/83.67 & $-1.67$ & $-2.67$ & $-0.33$ & $-1.33$ & $+0.00$ & $-1.33$ \\
ANLI+FEVER & ANLI (ID) & s44 & W2 & Can./Neutral & 85.33/84.00 & 85.33/83.33 & 85.67/85.67 & 82.00/85.00 & -3.67/-0.00 & 82.00/83.33 & $-1.33$ & $-2.00$ & $+0.00$ & $+3.00$ & $+3.67$ & $+1.33$ \\
ANLI+FEVER & FEVER (ID) & s42 & W2 & Can./Neutral & 96.67/96.33 & 97.00/96.33 & 96.67/96.67 & 96.67/96.67 & -0.33/+0.00 & 96.67/96.33 & $-0.33$ & $-0.67$ & $+0.00$ & $+0.00$ & $+0.33$ & $-0.33$ \\
ANLI+FEVER & FEVER (ID) & s43 & W2 & Can./Neutral & 96.00/96.33 & 96.33/96.00 & 96.33/96.33 & 96.33/96.00 & -0.33/+0.00 & 96.00/96.00 & $+0.33$ & $-0.33$ & $+0.00$ & $-0.33$ & $+0.33$ & $+0.00$ \\
ANLI+FEVER & FEVER (ID) & s44 & W2 & Can./Neutral & 97.00/95.67 & 97.00/96.33 & 96.00/96.33 & 13.00/96.33 & -83.00/-0.67 & 13.00/95.67 & $-1.33$ & $-0.67$ & $+0.33$ & $+83.33$ & $+82.33$ & $+82.67$ \\
ANLI+FEVER & POL900 & s42 & W2 & Can./Neutral & 90.44/89.00 & 91.22/89.44 & 88.78/90.78 & 83.56/91.44 & -6.00/+0.22 & 83.56/89.00 & $-1.44$ & $-1.78$ & $+2.00$ & $+7.89$ & $+6.22$ & $+5.44$ \\
ANLI+FEVER & POL900 & s43 & W2 & Can./Neutral & 91.22/88.89 & 91.44/89.33 & 90.67/91.11 & 90.78/90.44 & -0.11/-1.11 & 90.67/88.89 & $-2.33$ & $-2.11$ & $+0.44$ & $-0.33$ & $-1.00$ & $-1.78$ \\
ANLI+FEVER & POL900 & s44 & W2 & Can./Neutral & 91.11/90.78 & 91.44/90.44 & 90.67/91.67 & 53.56/91.67 & -37.44/+0.33 & 53.56/90.44 & $-0.33$ & $-1.00$ & $+1.00$ & $+38.11$ & $+37.78$ & $+36.89$ \\
\midrule
BoolQ+FEVER & ANLI (HO) & s42 & W2 & Can./Neutral & 78.67/78.67 & 77.67/78.00 & 69.67/77.67 & 72.67/77.33 & +4.00/+0.33 & 69.67/77.33 & $+0.00$ & $+0.33$ & $+8.00$ & $+4.67$ & $-3.67$ & $+7.67$ \\
BoolQ+FEVER & ANLI (HO) & s43 & W2 & Can./Neutral & 79.33/79.67 & 76.67/76.67 & 78.33/79.00 & 76.00/77.00 & +0.33/+1.00 & 76.00/76.67 & $+0.33$ & $+0.00$ & $+0.67$ & $+1.00$ & $+0.67$ & $+0.67$ \\
BoolQ+FEVER & ANLI (HO) & s44 & W2 & Can./Neutral & 77.33/82.33 & 77.33/82.67 & 71.67/81.00 & 72.33/81.00 & +0.67/-0.33 & 71.67/81.00 & $+5.00$ & $+5.33$ & $+9.33$ & $+8.67$ & $-1.00$ & $+9.33$ \\
BoolQ+FEVER & BoolQ (ID) & s42 & W2 & Can./Neutral & 93.00/91.67 & 93.67/92.67 & 91.00/92.33 & 93.00/92.67 & +1.33/-0.67 & 91.00/91.67 & $-1.33$ & $-1.00$ & $+1.33$ & $-0.33$ & $-2.00$ & $+0.67$ \\
BoolQ+FEVER & BoolQ (ID) & s43 & W2 & Can./Neutral & 92.33/92.00 & 92.67/92.33 & 91.00/92.67 & 86.00/92.33 & -5.33/-0.67 & 86.00/92.00 & $-0.33$ & $-0.33$ & $+1.67$ & $+6.33$ & $+4.67$ & $+6.00$ \\
BoolQ+FEVER & BoolQ (ID) & s44 & W2 & Can./Neutral & 92.33/93.33 & 25.67/93.33 & 91.00/92.67 & 6.33/94.00 & -18.00/+1.33 & 6.33/92.67 & $+1.00$ & $+67.67$ & $+1.67$ & $+87.67$ & $+19.33$ & $+86.33$ \\
BoolQ+FEVER & FEVER (ID) & s42 & W2 & Can./Neutral & 96.67/96.67 & 96.00/96.67 & 97.00/97.00 & 96.67/96.33 & +0.33/-0.67 & 96.00/96.33 & $+0.00$ & $+0.67$ & $+0.00$ & $-0.33$ & $-1.00$ & $+0.33$ \\
BoolQ+FEVER & FEVER (ID) & s43 & W2 & Can./Neutral & 97.33/97.33 & 97.33/97.00 & 97.33/96.67 & 89.67/96.33 & -7.67/+0.00 & 89.67/96.33 & $+0.00$ & $-0.33$ & $-0.67$ & $+6.67$ & $+7.67$ & $+6.67$ \\
BoolQ+FEVER & FEVER (ID) & s44 & W2 & Can./Neutral & 97.00/96.67 & 97.00/96.33 & 97.00/96.67 & 95.33/97.00 & -1.67/+0.67 & 95.33/96.33 & $-0.33$ & $-0.67$ & $-0.33$ & $+1.67$ & $+2.33$ & $+1.00$ \\
BoolQ+FEVER & POL900 & s42 & W2 & Can./Neutral & 89.44/89.00 & 89.11/89.11 & 85.89/89.00 & 87.44/88.78 & +1.89/-0.33 & 85.89/88.78 & $-0.44$ & $+0.00$ & $+3.11$ & $+1.33$ & $-2.22$ & $+2.89$ \\
BoolQ+FEVER & POL900 & s43 & W2 & Can./Neutral & 89.67/89.67 & 88.89/88.67 & 88.89/89.44 & 83.89/88.56 & -4.22/+0.11 & 83.89/88.56 & $+0.00$ & $-0.22$ & $+0.56$ & $+4.67$ & $+4.33$ & $+4.67$ \\
BoolQ+FEVER & POL900 & s44 & W2 & Can./Neutral & 88.89/90.78 & 66.67/90.78 & 86.56/90.11 & 58.00/90.67 & -6.33/+0.56 & 58.00/90.11 & $+1.89$ & $+24.11$ & $+3.56$ & $+32.67$ & $+6.89$ & $+32.11$ \\
\midrule
ANLI+BoolQ & FEVER (HO) & s42 & W1r & Can./Neutral & 97.00/96.67 & 96.67/96.33 & 96.67/96.00 & 63.33/95.67 & -33.00/+0.00 & 63.33/95.67 & $-0.33$ & $-0.33$ & $-0.67$ & $+32.33$ & $+33.00$ & $+32.33$ \\
ANLI+BoolQ & FEVER (HO) & s43 & W2 & Can./Neutral & 97.00/96.67 & 83.33/96.33 & 97.33/97.33 & 16.67/97.00 & -67.00/-0.00 & 16.67/96.33 & $-0.33$ & $+13.00$ & $+0.00$ & $+80.33$ & $+67.00$ & $+79.67$ \\
ANLI+BoolQ & FEVER (HO) & s44 & W2 & Can./Neutral & 96.67/97.67 & 96.33/97.67 & 96.67/98.00 & 96.33/97.00 & +0.00/-1.00 & 96.33/97.00 & $+1.00$ & $+1.33$ & $+1.33$ & $+0.67$ & $-1.00$ & $+0.67$ \\
ANLI+BoolQ & ANLI (ID) & s42 & W1r & Can./Neutral & 88.00/86.00 & 87.33/87.67 & 87.67/86.33 & 85.67/86.00 & -1.33/-2.00 & 85.67/86.00 & $-2.00$ & $+0.33$ & $-1.33$ & $+0.33$ & $-0.67$ & $+0.33$ \\
ANLI+BoolQ & ANLI (ID) & s43 & W2 & Can./Neutral & 85.67/87.00 & 85.67/88.00 & 85.33/87.33 & 32.00/87.33 & -53.33/-1.00 & 32.00/87.00 & $+1.33$ & $+2.33$ & $+2.00$ & $+55.33$ & $+52.33$ & $+55.00$ \\
ANLI+BoolQ & ANLI (ID) & s44 & W2 & Can./Neutral & 87.00/85.67 & 87.00/86.33 & 86.67/84.00 & 86.67/85.67 & +0.00/+1.00 & 86.67/84.00 & $-1.33$ & $-0.67$ & $-2.67$ & $-1.00$ & $+1.00$ & $-2.67$ \\
ANLI+BoolQ & BoolQ (ID) & s42 & W1r & Can./Neutral & 93.33/93.33 & 93.00/94.00 & 93.67/93.00 & 93.00/92.00 & -0.33/-1.67 & 93.00/92.00 & $+0.00$ & $+1.00$ & $-0.67$ & $-1.00$ & $-1.33$ & $-1.00$ \\
ANLI+BoolQ & BoolQ (ID) & s43 & W2 & Can./Neutral & 92.00/93.00 & 41.00/93.67 & 91.67/93.67 & 45.33/93.67 & +4.67/-0.67 & 41.00/93.00 & $+1.00$ & $+52.67$ & $+2.00$ & $+48.33$ & $-5.33$ & $+52.00$ \\
ANLI+BoolQ & BoolQ (ID) & s44 & W2 & Can./Neutral & 91.67/91.33 & 93.00/92.33 & 93.00/92.00 & 79.67/93.33 & -14.67/+0.33 & 79.67/91.33 & $-0.33$ & $-0.67$ & $-1.00$ & $+13.67$ & $+15.00$ & $+11.67$ \\
ANLI+BoolQ & POL900 & s42 & W1r & Can./Neutral & 92.78/92.00 & 92.33/92.67 & 92.67/91.78 & 80.67/91.22 & -11.56/-1.22 & 80.67/91.22 & $-0.78$ & $+0.33$ & $-0.89$ & $+10.56$ & $+10.33$ & $+10.56$ \\
ANLI+BoolQ & POL900 & s43 & W2 & Can./Neutral & 91.56/92.22 & 70.00/92.67 & 91.44/92.78 & 31.33/92.67 & -38.56/-0.56 & 31.33/92.22 & $+0.67$ & $+22.67$ & $+1.33$ & $+61.33$ & $+38.00$ & $+60.89$ \\
ANLI+BoolQ & POL900 & s44 & W2 & Can./Neutral & 91.78/91.56 & 92.11/92.11 & 92.11/91.33 & 87.56/92.00 & -4.89/+0.11 & 87.56/91.33 & $-0.22$ & $+0.00$ & $-0.78$ & $+4.44$ & $+5.00$ & $+3.78$ \\
\bottomrule
\end{tabular}
}
\end{table}

\begin{table}[htbp]
\centering
\caption{\textbf{Complete Per-Seed Scores and Paired Deltas: Capacity (\textsc{Base} $r=64$), Supervision Weighting (\textsc{SanSi} $T_{\mathrm{train}}=8$), and Origin Discrepancy (\textsc{SanSi} $T_{\mathrm{train}}=4$) on \texttt{POL900}.} Provenance tags distinguish fresh Phase-1 (\texttt{P1}, seed-tied eval), Phase-1 reload (\texttt{P1r}, \texttt{eval\_seed=42}), Wave-1 fresh (\texttt{W1}), Wave-1 reload (\texttt{W1r}), and Wave-2 fresh (\texttt{W2}).}
\label{tab:app_perseed_cap_sup}
\scriptsize
\setlength{\tabcolsep}{2.6pt}
\resizebox{\textwidth}{!}{%
\begin{tabular}{@{}lllcl|cccccc|cccccc@{}}
\toprule
Regime & $T_{\mathrm{eval}}$ & Seed & Prov. & Arm / Contrast & $C$ & $P$ & $O$ & $D$ & $I$ & $w_4$ & $\Delta C$ & $\Delta P$ & $\Delta O$ & $\Delta D$ & $\Delta I$ & $\Delta w_4$ \\
\midrule
\multicolumn{17}{l}{\textit{Part A: Rank-Matched Capacity: Base Ouro-2.6B $r=64$, $\alpha=128$, $T_{\mathrm{train}}=8$, shared (\texttt{POL900}; $\Delta = \text{Neutral} - \text{Can.}$)}} \\
Base $r{=}64$ & 1 & s42 & W2 & Can./Neutral & 82.00/80.67 & 82.11/81.33 & 21.22/81.11 & 18.89/81.78 & -2.44/+0.00 & 18.89/80.67 & $-1.33$ & $-0.78$ & $+59.89$ & $+62.89$ & $+2.44$ & $+61.78$ \\
Base $r{=}64$ & 1 & s43 & W2 & Can./Neutral & 81.44/81.67 & 81.78/82.22 & 63.33/81.33 & 55.78/81.56 & -7.89/-0.33 & 55.78/81.33 & $+0.22$ & $+0.44$ & $+18.00$ & $+25.78$ & $+7.56$ & $+25.56$ \\
Base $r{=}64$ & 1 & s44 & W2 & Can./Neutral & 82.78/81.00 & 83.00/81.11 & 17.33/80.22 & 16.56/80.67 & -1.00/+0.33 & 16.56/80.22 & $-1.78$ & $-1.89$ & $+62.89$ & $+64.11$ & $+1.33$ & $+63.67$ \\
Base $r{=}64$ & 8 & s42 & W2 & Can./Neutral & 90.44/92.44 & 90.44/92.56 & 85.11/91.44 & 55.78/91.78 & -29.33/+0.22 & 55.78/91.44 & $+2.00$ & $+2.11$ & $+6.33$ & $+36.00$ & $+29.56$ & $+35.67$ \\
Base $r{=}64$ & 8 & s43 & W2 & Can./Neutral & 91.56/91.33 & 91.67/91.56 & 89.44/90.78 & 89.22/87.67 & -0.33/-3.33 & 89.22/87.67 & $-0.22$ & $-0.11$ & $+1.33$ & $-1.56$ & $-3.00$ & $-1.56$ \\
Base $r{=}64$ & 8 & s44 & W2 & Can./Neutral & 92.44/91.78 & 92.00/91.89 & 88.00/91.44 & 83.89/91.89 & -3.67/+0.33 & 83.89/91.44 & $-0.67$ & $-0.11$ & $+3.44$ & $+8.00$ & $+4.00$ & $+7.56$ \\
\midrule
\multicolumn{17}{l}{\textit{Part B: Supervision Weighting: SanSi-2.6B $r=64$, $T_{\mathrm{train}}=8$, 8-slot (\texttt{POL900}, $T_{\mathrm{eval}}=8$)}} \\
SanSi Unif. & 8 & s42 & W1r & Can./Neutral & 91.78/90.33 & 89.44/90.44 & 91.00/91.22 & 89.67/91.67 & +1.00/+0.33 & 89.44/90.33 & $-1.44$ & $+1.00$ & $+0.22$ & $+2.00$ & $-0.67$ & $+0.89$ \\
SanSi Late (W2) & 8 & s42 & W2 & Late vs.\ Unif. & $89.44$ & $67.11$ & $89.22$ & $42.67$ & $-24.22$ & $42.67$ & $-2.33$ & $-22.33$ & $-1.78$ & $-47.00$ & $-25.22$ & $-46.78$ \\
SanSi Unif. & 8 & s43 & W2 & Can./Neutral & 90.22/92.44 & 75.78/91.89 & 90.44/91.56 & 84.56/92.11 & +8.56/+1.11 & 75.78/91.56 & $+2.22$ & $+16.11$ & $+1.11$ & $+7.56$ & $-7.44$ & $+15.78$ \\
SanSi Late (W2) & 8 & s43 & W2 & Late vs.\ Unif. & $92.00$ & $91.00$ & $92.44$ & $80.22$ & $-11.22$ & $80.22$ & $+1.78$ & $+15.22$ & $+2.00$ & $-4.33$ & $-19.78$ & $+4.44$ \\
SanSi Unif. & 8 & s44 & W2 & Can./Neutral & 91.67/91.33 & 90.89/91.33 & 91.11/91.44 & 89.56/91.78 & -0.78/+0.33 & 89.56/91.33 & $-0.33$ & $+0.44$ & $+0.33$ & $+2.22$ & $+1.11$ & $+1.78$ \\
SanSi Late (W2) & 8 & s44 & W2 & Late vs.\ Unif. & $90.56$ & $78.33$ & $90.56$ & $67.78$ & $-10.56$ & $67.78$ & $-1.11$ & $-12.56$ & $-0.56$ & $-21.78$ & $-9.78$ & $-21.78$ \\
SanSi Late (W1) & 8 & s42 & W1 & W2$-$W1 flip & $91.56$ & $83.56$ & $91.11$ & $91.11$ & $+8.00$ & $83.56$ & $-2.11$ & $-16.44$ & $-1.89$ & $-48.44$ & $-32.22$ & $-40.89$ \\
\midrule
\multicolumn{17}{l}{\textit{Part C: Origin Discrepancy: SanSi-2.6B $T_{\mathrm{train}}=4$ Canonical (Phase-1 Fresh, Phase-1 $s42$ Reload, Wave-2 Fresh; \texttt{POL900})}} \\
SanSi T4 P1 & 4 & s42 & P1 & Can.\ (seed eval) & $91.33$ & $85.22$ & $90.89$ & $67.56$ & $-17.22$ & $67.56$ & \textendash{} & \textendash{} & \textendash{} & \textendash{} & \textendash{} & \textendash{} \\
SanSi T4 P1 & 4 & s43 & P1 & Can.\ (seed eval) & $89.56$ & $88.44$ & $89.44$ & $84.11$ & $-4.22$ & $84.11$ & \textendash{} & \textendash{} & \textendash{} & \textendash{} & \textendash{} & \textendash{} \\
SanSi T4 P1 & 4 & s44 & P1 & Can.\ (seed eval) & $91.78$ & $91.78$ & $91.89$ & $85.00$ & $-6.89$ & $85.00$ & \textendash{} & \textendash{} & \textendash{} & \textendash{} & \textendash{} & \textendash{} \\
SanSi T4 P1 & 8 & s42 & P1 & Can.\ (seed eval) & $90.44$ & $84.11$ & $90.11$ & $62.22$ & $-21.56$ & $62.22$ & \textendash{} & \textendash{} & \textendash{} & \textendash{} & \textendash{} & \textendash{} \\
SanSi T4 P1 & 8 & s43 & P1 & Can.\ (seed eval) & $89.44$ & $83.22$ & $89.33$ & $66.22$ & $-16.89$ & $66.22$ & \textendash{} & \textendash{} & \textendash{} & \textendash{} & \textendash{} & \textendash{} \\
SanSi T4 P1 & 8 & s44 & P1 & Can.\ (seed eval) & $92.00$ & $91.56$ & $92.22$ & $65.11$ & $-26.67$ & $65.11$ & \textendash{} & \textendash{} & \textendash{} & \textendash{} & \textendash{} & \textendash{} \\
SanSi T4 P1r & 1 & s42 & P1r & Can.\ (eval42) & $84.44$ & $83.33$ & $76.89$ & $49.67$ & $-26.11$ & $49.67$ & \textendash{} & \textendash{} & \textendash{} & \textendash{} & \textendash{} & \textendash{} \\
SanSi T4 W2 & 1 & s43 & W2 & Can.\ (eval42) & $84.22$ & $83.44$ & $65.11$ & $56.56$ & $-7.78$ & $56.56$ & \textendash{} & \textendash{} & \textendash{} & \textendash{} & \textendash{} & \textendash{} \\
SanSi T4 W2 & 1 & s44 & W2 & Can.\ (eval42) & $84.56$ & $85.44$ & $59.89$ & $52.56$ & $-8.22$ & $52.56$ & \textendash{} & \textendash{} & \textendash{} & \textendash{} & \textendash{} & \textendash{} \\
SanSi T4 P1r & 4 & s42 & P1r & Can.\ (eval42) & $91.33$ & $85.22$ & $90.89$ & $67.67$ & $-17.11$ & $67.67$ & \textendash{} & \textendash{} & \textendash{} & \textendash{} & \textendash{} & \textendash{} \\
SanSi T4 W2 & 4 & s43 & W2 & Can.\ (eval42) & $92.11$ & $91.56$ & $91.56$ & $91.11$ & $+0.11$ & $91.11$ & \textendash{} & \textendash{} & \textendash{} & \textendash{} & \textendash{} & \textendash{} \\
SanSi T4 W2 & 4 & s44 & W2 & Can.\ (eval42) & $91.56$ & $91.56$ & $91.33$ & $89.44$ & $-1.89$ & $89.44$ & \textendash{} & \textendash{} & \textendash{} & \textendash{} & \textendash{} & \textendash{} \\
SanSi T4 P1r & 8 & s42 & P1r & Can.\ (eval42) & $90.56$ & $84.00$ & $90.11$ & $62.11$ & $-21.44$ & $62.11$ & \textendash{} & \textendash{} & \textendash{} & \textendash{} & \textendash{} & \textendash{} \\
SanSi T4 W2 & 8 & s43 & W2 & Can.\ (eval42) & $92.44$ & $91.11$ & $91.11$ & $91.44$ & $+1.67$ & $91.11$ & \textendash{} & \textendash{} & \textendash{} & \textendash{} & \textendash{} & \textendash{} \\
SanSi T4 W2 & 8 & s44 & W2 & Can.\ (eval42) & $91.11$ & $91.44$ & $91.11$ & $88.89$ & $-2.56$ & $88.89$ & \textendash{} & \textendash{} & \textendash{} & \textendash{} & \textendash{} & \textendash{} \\
\bottomrule
\end{tabular}
}
\end{table}

\begin{table}[htbp]
\centering
\caption{\textbf{Complete Per-Seed $3\times 2$ Factorial Results (Part 1: Lexical \& Neutral Headers) on \textsc{SanSi-2.6B} ($T_{\mathrm{train}}=4$, \texttt{POL900}) Across $T\in\{1,4,8\}$.} Every individual seed ($s42, s43, s44$) is shown with exact provenance (\texttt{P1r}/\texttt{W1r}/\texttt{W2}), all six core metrics ($C, P, O, D, I, w_4$), eval-time repair targets ($N_1, H_1$), and repair gains ($N_1{-}D, H_1{-}D$), alongside pure Wave-2 fresh $s43/44$ means for mixed-origin cells.}
\label{tab:app_perseed_fact}
\scriptsize
\renewcommand{\arraystretch}{0.88}
\setlength{\tabcolsep}{2.5pt}
\resizebox{\textwidth}{!}{%
\begin{tabular}{@{}llcl|cccccccccc@{}}
\toprule
Training Cell & $T$ & Seed & Prov. & $C$ & $P$ & $O$ & $D$ & $I$ & $w_4$ & $N_1$ & $H_1$ & $N_1{-}D$ & $H_1{-}D$ \\
\midrule
Lexical / Fixed & 1 & s42 & P1r & 84.44 & 83.33 & 76.89 & 49.67 & -26.11 & 49.67 & 76.33 & 77.67 & +26.67 & +28.00 \\
Lexical / Fixed & 1 & s43 & W2 & 84.22 & 83.44 & 65.11 & 56.56 & -7.78 & 56.56 & 67.33 & 68.67 & +10.78 & +12.11 \\
Lexical / Fixed & 1 & s44 & W2 & 84.56 & 85.44 & 59.89 & 52.56 & -8.22 & 52.56 & 58.67 & 62.00 & +6.11 & +9.44 \\
\quad\textit{W2 fresh mean (43/44)} & 1 & 43/44 & W2 & 84.39 & 84.44 & 62.50 & 54.56 & -8.00 & 54.56 & 63.00 & 65.33 & +8.44 & +10.78 \\
Lexical / Fixed & 4 & s42 & P1r & 91.33 & 85.22 & 90.89 & 67.67 & -17.11 & 67.67 & 90.22 & 90.67 & +22.56 & +23.00 \\
Lexical / Fixed & 4 & s43 & W2 & 92.11 & 91.56 & 91.56 & 91.11 & +0.11 & 91.11 & 91.44 & 91.44 & +0.33 & +0.33 \\
Lexical / Fixed & 4 & s44 & W2 & 91.56 & 91.56 & 91.33 & 89.44 & -1.89 & 89.44 & 90.44 & 90.78 & +1.00 & +1.33 \\
Lexical / Fixed & 8 & s42 & P1r & 90.56 & 84.00 & 90.11 & 62.11 & -21.44 & 62.11 & 89.89 & 89.78 & +27.78 & +27.67 \\
Lexical / Fixed & 8 & s43 & W2 & 92.44 & 91.11 & 91.11 & 91.44 & +1.67 & 91.11 & 91.33 & 90.89 & -0.11 & -0.56 \\
Lexical / Fixed & 8 & s44 & W2 & 91.11 & 91.44 & 91.11 & 88.89 & -2.56 & 88.89 & 90.56 & 91.22 & +1.67 & +2.33 \\
\quad\textit{W2 fresh mean (43/44)} & 8 & 43/44 & W2 & 91.78 & 91.28 & 91.11 & 90.17 & -0.44 & 90.00 & 90.94 & 91.06 & +0.78 & +0.89 \\
\midrule
Lexical / Random & 1 & s42 & W1r & 83.89 & 70.44 & 82.89 & 66.33 & -3.11 & 66.33 & 82.89 & 83.11 & +16.56 & +16.78 \\
Lexical / Random & 1 & s43 & W2 & 83.11 & 83.11 & 82.00 & 81.44 & -0.56 & 81.44 & 81.89 & 82.33 & +0.44 & +0.89 \\
Lexical / Random & 1 & s44 & W2 & 83.33 & 82.67 & 83.33 & 82.67 & +0.00 & 82.67 & 83.33 & 83.56 & +0.67 & +0.89 \\
\quad\textit{W2 fresh mean (43/44)} & 1 & 43/44 & W2 & 83.22 & 82.89 & 82.67 & 82.06 & -0.28 & 82.06 & 82.61 & 82.94 & +0.56 & +0.89 \\
Lexical / Random & 4 & s42 & W1r & 91.00 & 41.89 & 91.56 & 48.89 & +6.44 & 41.89 & 91.78 & 91.67 & +42.89 & +42.78 \\
Lexical / Random & 4 & s43 & W2 & 92.22 & 92.11 & 92.00 & 91.78 & -0.11 & 91.78 & 91.78 & 91.89 & +0.00 & +0.11 \\
Lexical / Random & 4 & s44 & W2 & 91.22 & 79.44 & 91.11 & 81.22 & +1.89 & 79.44 & 90.89 & 91.33 & +9.67 & +10.11 \\
Lexical / Random & 8 & s42 & W1r & 89.33 & 44.78 & 89.89 & 50.67 & +5.33 & 44.78 & 90.22 & 90.11 & +39.56 & +39.44 \\
Lexical / Random & 8 & s43 & W2 & 92.22 & 92.00 & 91.44 & 91.89 & +0.67 & 91.44 & 91.67 & 91.67 & -0.22 & -0.22 \\
Lexical / Random & 8 & s44 & W2 & 91.11 & 68.67 & 90.78 & 67.22 & -1.11 & 67.22 & 90.67 & 91.00 & +23.44 & +23.78 \\
\quad\textit{W2 fresh mean (43/44)} & 8 & 43/44 & W2 & 91.67 & 80.33 & 91.11 & 79.56 & -0.22 & 79.33 & 91.17 & 91.33 & +11.61 & +11.78 \\
\midrule
Neutral / Fixed & 1 & s42 & W1r & 84.33 & 84.33 & 74.67 & 75.22 & +0.56 & 74.67 & 76.56 & 77.33 & +1.33 & +2.11 \\
Neutral / Fixed & 1 & s43 & W2 & 83.22 & 82.89 & 63.67 & 58.56 & -4.78 & 58.56 & 64.56 & 65.11 & +6.00 & +6.56 \\
Neutral / Fixed & 1 & s44 & W2 & 85.33 & 85.00 & 62.22 & 46.22 & -15.67 & 46.22 & 64.44 & 69.11 & +18.22 & +22.89 \\
\quad\textit{W2 fresh mean (43/44)} & 1 & 43/44 & W2 & 84.28 & 83.94 & 62.94 & 52.39 & -10.22 & 52.39 & 64.50 & 67.11 & +12.11 & +14.72 \\
Neutral / Fixed & 4 & s42 & W1r & 92.22 & 91.89 & 92.11 & 92.11 & +0.33 & 91.89 & 92.11 & 92.22 & +0.00 & +0.11 \\
Neutral / Fixed & 4 & s43 & W2 & 91.44 & 91.78 & 89.78 & 89.89 & -0.22 & 89.78 & 90.11 & 90.11 & +0.22 & +0.22 \\
Neutral / Fixed & 4 & s44 & W2 & 92.22 & 92.22 & 91.78 & 91.33 & -0.44 & 91.33 & 91.78 & 91.78 & +0.44 & +0.44 \\
Neutral / Fixed & 8 & s42 & W1r & 91.44 & 91.67 & 91.78 & 91.78 & -0.22 & 91.44 & 92.00 & 92.00 & +0.22 & +0.22 \\
Neutral / Fixed & 8 & s43 & W2 & 90.67 & 90.89 & 90.67 & 90.33 & -0.56 & 90.33 & 90.33 & 90.44 & +0.00 & +0.11 \\
Neutral / Fixed & 8 & s44 & W2 & 91.78 & 91.44 & 91.11 & 91.22 & +0.44 & 91.11 & 91.56 & 91.56 & +0.33 & +0.33 \\
\quad\textit{W2 fresh mean (43/44)} & 8 & 43/44 & W2 & 91.22 & 91.17 & 90.89 & 90.78 & -0.06 & 90.72 & 90.94 & 91.00 & +0.17 & +0.22 \\
\midrule
Neutral / Random & 1 & s42 & P1r & 83.67 & 83.44 & 83.00 & 82.78 & +0.00 & 82.78 & 82.89 & 82.89 & +0.11 & +0.11 \\
Neutral / Random & 1 & s43 & W2 & 83.44 & 83.89 & 81.56 & 82.11 & +0.11 & 81.56 & 82.11 & 82.00 & +0.00 & -0.11 \\
Neutral / Random & 1 & s44 & W2 & 84.56 & 84.33 & 84.33 & 83.78 & -0.33 & 83.78 & 84.11 & 84.44 & +0.33 & +0.67 \\
\quad\textit{W2 fresh mean (43/44)} & 1 & 43/44 & W2 & 84.00 & 84.11 & 82.94 & 82.94 & -0.11 & 82.67 & 83.11 & 83.22 & +0.17 & +0.28 \\
Neutral / Random & 4 & s42 & P1r & 92.00 & 92.00 & 92.78 & 92.44 & -0.33 & 92.00 & 92.44 & 92.56 & +0.00 & +0.11 \\
Neutral / Random & 4 & s43 & W2 & 91.56 & 91.67 & 91.78 & 92.22 & +0.33 & 91.56 & 92.11 & 92.00 & -0.11 & -0.22 \\
Neutral / Random & 4 & s44 & W2 & 91.22 & 91.67 & 91.44 & 91.78 & -0.11 & 91.22 & 91.44 & 91.33 & -0.33 & -0.44 \\
Neutral / Random & 8 & s42 & P1r & 91.11 & 91.11 & 92.11 & 92.11 & +0.00 & 91.11 & 92.22 & 91.89 & +0.11 & -0.22 \\
Neutral / Random & 8 & s43 & W2 & 91.11 & 91.67 & 91.78 & 92.00 & -0.33 & 91.11 & 91.67 & 91.67 & -0.33 & -0.33 \\
Neutral / Random & 8 & s44 & W2 & 91.22 & 91.33 & 91.22 & 91.33 & +0.00 & 91.22 & 91.56 & 91.33 & +0.22 & +0.00 \\
\quad\textit{W2 fresh mean (43/44)} & 8 & 43/44 & W2 & 91.17 & 91.50 & 91.50 & 91.67 & -0.17 & 91.17 & 91.61 & 91.50 & -0.06 & -0.17 \\
\bottomrule
\end{tabular}
}
\end{table}

\begin{table}[htbp]
\centering
\caption{\textbf{Complete Per-Seed $3\times 2$ Factorial Results (Part 2: Headerless Cells) on \textsc{SanSi-2.6B} ($T_{\mathrm{train}}=4$, \texttt{POL900}) Across $T\in\{1,4,8\}$.} All Headerless runs (\texttt{def\_only\_fixed} and \texttt{def\_only\_rand}) are pure Wave-2 fresh ($n=3$), reporting all six core metrics ($C, P, O, D, I, w_4$) and eval-time repair metrics ($N_1, H_1, N_1{-}D, H_1{-}D$).}
\label{tab:app_perseed_fact2}
\scriptsize
\renewcommand{\arraystretch}{0.88}
\setlength{\tabcolsep}{2.5pt}
\resizebox{\textwidth}{!}{%
\begin{tabular}{@{}llcl|cccccccccc@{}}
\toprule
Training Cell & $T$ & Seed & Prov. & $C$ & $P$ & $O$ & $D$ & $I$ & $w_4$ & $N_1$ & $H_1$ & $N_1{-}D$ & $H_1{-}D$ \\
\midrule
Headerless / Fixed & 1 & s42 & W2 & 84.67 & 84.89 & 76.22 & 63.11 & -13.33 & 63.11 & 76.22 & 76.78 & +13.11 & +13.67 \\
Headerless / Fixed & 1 & s43 & W2 & 83.00 & 83.11 & 59.67 & 57.22 & -2.56 & 57.22 & 61.22 & 62.00 & +4.00 & +4.78 \\
Headerless / Fixed & 1 & s44 & W2 & 84.78 & 84.44 & 58.56 & 30.33 & -27.89 & 30.33 & 57.33 & 59.44 & +27.00 & +29.11 \\
Headerless / Fixed & 4 & s42 & W2 & 91.44 & 91.44 & 90.44 & 87.56 & -2.89 & 87.56 & 90.33 & 90.44 & +2.78 & +2.89 \\
Headerless / Fixed & 4 & s43 & W2 & 91.67 & 91.89 & 88.56 & 88.11 & -0.67 & 88.11 & 88.89 & 88.89 & +0.78 & +0.78 \\
Headerless / Fixed & 4 & s44 & W2 & 90.44 & 89.89 & 90.33 & 82.44 & -7.33 & 82.44 & 90.44 & 90.33 & +8.00 & +7.89 \\
Headerless / Fixed & 8 & s42 & W2 & 91.22 & 91.56 & 90.44 & 87.00 & -3.78 & 87.00 & 90.00 & 90.33 & +3.00 & +3.33 \\
Headerless / Fixed & 8 & s43 & W2 & 91.67 & 91.44 & 90.44 & 85.22 & -5.00 & 85.22 & 90.44 & 90.56 & +5.22 & +5.33 \\
Headerless / Fixed & 8 & s44 & W2 & 90.44 & 89.78 & 90.56 & 65.44 & -24.44 & 65.44 & 90.33 & 90.89 & +24.89 & +25.44 \\
\midrule
Headerless / Random & 1 & s42 & W2 & 84.11 & 82.67 & 84.00 & 84.11 & +1.56 & 82.67 & 84.22 & 84.56 & +0.11 & +0.44 \\
Headerless / Random & 1 & s43 & W2 & 82.56 & 82.67 & 82.00 & 82.56 & +0.44 & 82.00 & 81.56 & 82.11 & -1.00 & -0.44 \\
Headerless / Random & 1 & s44 & W2 & 84.89 & 84.78 & 84.33 & 84.33 & +0.11 & 84.33 & 84.56 & 84.89 & +0.22 & +0.56 \\
Headerless / Random & 4 & s42 & W2 & 92.22 & 92.00 & 92.11 & 92.11 & +0.22 & 92.00 & 91.89 & 92.11 & -0.22 & +0.00 \\
Headerless / Random & 4 & s43 & W2 & 91.67 & 92.33 & 92.11 & 92.00 & -0.78 & 91.67 & 91.78 & 92.11 & -0.22 & +0.11 \\
Headerless / Random & 4 & s44 & W2 & 91.56 & 91.56 & 91.33 & 91.56 & +0.22 & 91.33 & 91.33 & 91.33 & -0.22 & -0.22 \\
Headerless / Random & 8 & s42 & W2 & 91.44 & 88.00 & 91.89 & 91.78 & +3.33 & 88.00 & 91.89 & 92.00 & +0.11 & +0.22 \\
Headerless / Random & 8 & s43 & W2 & 91.67 & 91.67 & 91.33 & 91.33 & +0.00 & 91.33 & 91.11 & 91.22 & -0.22 & -0.11 \\
Headerless / Random & 8 & s44 & W2 & 91.22 & 91.33 & 91.44 & 91.44 & -0.11 & 91.22 & 91.11 & 91.22 & -0.33 & -0.22 \\
\bottomrule
\end{tabular}
}
\end{table}

\begin{table}[htbp]
\centering
\caption{\textbf{Paired Per-Seed Random$-$Fixed Contrasts ($T\in\{1,4,8\}$) and Full Per-Seed $T=8$ Eval-Time Prompt Repair Across All Canonical Cohorts (\texttt{POL900}).} Part A separates \texttt{P1r/W1r} $s42$ from pure Wave-2 fresh $s43/44$ for mixed-origin pairs across all six metrics ($\Delta C, \Delta P, \Delta O, \Delta D, \Delta I, \Delta w_4$). Part B prints exact per-seed $C, D, N_1, H_1, N_1{-}D, H_1{-}D$ at $T=8$ for every canonical-trained checkpoint.}
\label{tab:app_perseed_repair}
\scriptsize
\renewcommand{\arraystretch}{0.86}
\setlength{\tabcolsep}{2.6pt}
\resizebox{\textwidth}{!}{%
\begin{tabular}{@{}lllcl|cccccc@{}}
\toprule
Contrast / Cohort & $T$ & Seed & Prov. & Notes & $\Delta C$ & $\Delta P$ & $\Delta O$ & $\Delta D$ & $\Delta I$ & $\Delta w_4$ \\
\midrule
\multicolumn{11}{l}{\textit{Part A: Paired Random$-$Fixed Deltas on SanSi-2.6B $T_{\mathrm{train}}=4$ (\texttt{POL900})}} \\
Lexical (Rnd$-$Fix) & 1 & s42 & W1r$-$P1r & reload pair & $-0.56$ & $-12.89$ & $+6.00$ & $+16.67$ & $+23.00$ & $+16.67$ \\
Lexical (Rnd$-$Fix) & 1 & s43 & W2 & fresh W2 & $-1.11$ & $-0.33$ & $+16.89$ & $+24.89$ & $+7.22$ & $+24.89$ \\
Lexical (Rnd$-$Fix) & 1 & s44 & W2 & fresh W2 & $-1.22$ & $-2.78$ & $+23.44$ & $+30.11$ & $+8.22$ & $+30.11$ \\
Lexical (Rnd$-$Fix) & 4 & s42 & W1r$-$P1r & reload pair & $-0.33$ & $-43.33$ & $+0.67$ & $-18.78$ & $+23.56$ & $-25.78$ \\
Lexical (Rnd$-$Fix) & 4 & s43 & W2 & fresh W2 & $+0.11$ & $+0.56$ & $+0.44$ & $+0.67$ & $-0.22$ & $+0.67$ \\
Lexical (Rnd$-$Fix) & 4 & s44 & W2 & fresh W2 & $-0.33$ & $-12.11$ & $-0.22$ & $-8.22$ & $+3.78$ & $-10.00$ \\
Lexical (Rnd$-$Fix) & 8 & s42 & W1r$-$P1r & reload pair & $-1.22$ & $-39.22$ & $-0.22$ & $-11.44$ & $+26.78$ & $-17.33$ \\
Lexical (Rnd$-$Fix) & 8 & s43 & W2 & fresh W2 & $-0.22$ & $+0.89$ & $+0.33$ & $+0.44$ & $-1.00$ & $+0.33$ \\
Lexical (Rnd$-$Fix) & 8 & s44 & W2 & fresh W2 & $+0.00$ & $-22.78$ & $-0.33$ & $-21.67$ & $+1.44$ & $-21.67$ \\
\midrule
Neutral (Neutral$-$Fix) & 1 & s42 & P1r$-$W1r & reload pair & $-0.67$ & $-0.89$ & $+8.33$ & $+7.56$ & $-0.56$ & $+8.11$ \\
Neutral (Neutral$-$Fix) & 1 & s43 & W2 & fresh W2 & $+0.22$ & $+1.00$ & $+17.89$ & $+23.56$ & $+4.89$ & $+23.00$ \\
Neutral (Neutral$-$Fix) & 1 & s44 & W2 & fresh W2 & $-0.78$ & $-0.67$ & $+22.11$ & $+37.56$ & $+15.33$ & $+37.56$ \\
Neutral (Neutral$-$Fix) & 4 & s42 & P1r$-$W1r & reload pair & $-0.22$ & $+0.11$ & $+0.67$ & $+0.33$ & $-0.67$ & $+0.11$ \\
Neutral (Neutral$-$Fix) & 4 & s43 & W2 & fresh W2 & $+0.11$ & $-0.11$ & $+2.00$ & $+2.33$ & $+0.56$ & $+1.78$ \\
Neutral (Neutral$-$Fix) & 4 & s44 & W2 & fresh W2 & $-1.00$ & $-0.56$ & $-0.33$ & $+0.44$ & $+0.33$ & $-0.11$ \\
Neutral (Neutral$-$Fix) & 8 & s42 & P1r$-$W1r & reload pair & $-0.33$ & $-0.56$ & $+0.33$ & $+0.33$ & $+0.22$ & $-0.33$ \\
Neutral (Neutral$-$Fix) & 8 & s43 & W2 & fresh W2 & $+0.44$ & $+0.78$ & $+1.11$ & $+1.67$ & $+0.22$ & $+0.78$ \\
Neutral (Neutral$-$Fix) & 8 & s44 & W2 & fresh W2 & $-0.56$ & $-0.11$ & $+0.11$ & $+0.11$ & $-0.44$ & $+0.11$ \\
\midrule
Headerless (Rnd$-$Fix) & 1 & s42 & W2 & fresh W2 & $-0.56$ & $-2.22$ & $+7.78$ & $+21.00$ & $+14.89$ & $+19.56$ \\
Headerless (Rnd$-$Fix) & 1 & s43 & W2 & fresh W2 & $-0.44$ & $-0.44$ & $+22.33$ & $+25.33$ & $+3.00$ & $+24.78$ \\
Headerless (Rnd$-$Fix) & 1 & s44 & W2 & fresh W2 & $+0.11$ & $+0.33$ & $+25.78$ & $+54.00$ & $+28.00$ & $+54.00$ \\
Headerless (Rnd$-$Fix) & 4 & s42 & W2 & fresh W2 & $+0.78$ & $+0.56$ & $+1.67$ & $+4.56$ & $+3.11$ & $+4.44$ \\
Headerless (Rnd$-$Fix) & 4 & s43 & W2 & fresh W2 & $+0.00$ & $+0.44$ & $+3.56$ & $+3.89$ & $-0.11$ & $+3.56$ \\
Headerless (Rnd$-$Fix) & 4 & s44 & W2 & fresh W2 & $+1.11$ & $+1.67$ & $+1.00$ & $+9.11$ & $+7.56$ & $+8.89$ \\
Headerless (Rnd$-$Fix) & 8 & s42 & W2 & fresh W2 & $+0.22$ & $-3.56$ & $+1.44$ & $+4.78$ & $+7.11$ & $+1.00$ \\
Headerless (Rnd$-$Fix) & 8 & s43 & W2 & fresh W2 & $+0.00$ & $+0.22$ & $+0.89$ & $+6.11$ & $+5.00$ & $+6.11$ \\
Headerless (Rnd$-$Fix) & 8 & s44 & W2 & fresh W2 & $+0.78$ & $+1.56$ & $+0.89$ & $+26.00$ & $+24.33$ & $+25.78$ \\
\midrule
\multicolumn{11}{l}{\textit{Part B: Complete Per-Seed Inference-Time Prompt Changes at $T=8$ Across All Canonical-Trained Runs (\texttt{POL900})}} \\
Canonical Condition & $T_{\mathrm{tr}}$ & Seed & Prov. & Cohort & $C$ & $D$ & $N_1$ & $H_1$ & $N_1{-}D$ & $H_1{-}D$ \\
\midrule
SanSi $r{=}64$ Unif. & 8 & s42 & W1r & W1r & 91.78 & 89.67 & 91.00 & 90.78 & $+1.33$ & $+1.11$ \\
SanSi $r{=}64$ Unif. & 8 & s43 & W2 & W2 & 90.22 & 84.56 & 90.22 & 89.78 & $+5.67$ & $+5.22$ \\
SanSi $r{=}64$ Unif. & 8 & s44 & W2 & W2 & 91.67 & 89.56 & 91.44 & 91.56 & $+1.89$ & $+2.00$ \\
SanSi $r{=}64$ Unif. & 4 & s42 & P1r & P1r (damaged) & 90.56 & 62.11 & 89.89 & 89.78 & $+27.78$ & $+27.67$ \\
SanSi $r{=}64$ Unif. & 4 & s43 & W2 & W2 (intact) & 92.44 & 91.44 & 91.33 & 90.89 & $-0.11$ & $-0.56$ \\
SanSi $r{=}64$ Unif. & 4 & s44 & W2 & W2 (intact) & 91.11 & 88.89 & 90.56 & 91.22 & $+1.67$ & $+2.33$ \\
Base $r{=}16$ B+F & 8 & s42 & W2 & W2 & 89.44 & 87.44 & 85.89 & 86.56 & $-1.56$ & $-0.89$ \\
Base $r{=}16$ B+F & 8 & s43 & W2 & W2 & 89.67 & 83.89 & 89.00 & 89.22 & $+5.11$ & $+5.33$ \\
Base $r{=}16$ B+F & 8 & s44 & W2 & W2 & 88.89 & 58.00 & 86.00 & 85.67 & $+28.00$ & $+27.67$ \\
Base $r{=}64$ A+B & 8 & s42 & W2 & W2 & 90.44 & 55.78 & 85.56 & 83.89 & $+29.78$ & $+28.11$ \\
Base $r{=}64$ A+B & 8 & s43 & W2 & W2 & 91.56 & 89.22 & 89.33 & 89.22 & $+0.11$ & $+0.00$ \\
Base $r{=}64$ A+B & 8 & s44 & W2 & W2 & 92.44 & 83.89 & 88.44 & 88.67 & $+4.56$ & $+4.78$ \\
Base $r{=}16$ A+F & 8 & s42 & W2 & W2 & 90.44 & 83.56 & 88.22 & 88.89 & $+4.67$ & $+5.33$ \\
Base $r{=}16$ A+F & 8 & s43 & W2 & W2 & 91.22 & 90.78 & 90.11 & 90.44 & $-0.67$ & $-0.33$ \\
Base $r{=}16$ A+F & 8 & s44 & W2 & W2 & 91.11 & 53.56 & 89.78 & 90.00 & $+36.22$ & $+36.44$ \\
Base $r{=}16$ A+B & 8 & s42 & W1r & W1r & 92.78 & 80.67 & 91.89 & 91.67 & $+11.22$ & $+11.00$ \\
Base $r{=}16$ A+B & 8 & s43 & W2 & W2 & 91.56 & 31.33 & 91.11 & 91.89 & $+59.78$ & $+60.56$ \\
Base $r{=}16$ A+B & 8 & s44 & W2 & W2 & 91.78 & 87.56 & 92.11 & 92.22 & $+4.56$ & $+4.67$ \\
SanSi $r{=}64$ Late & 8 & s42 & W2 & W2 & 89.44 & 42.67 & 88.89 & 89.22 & $+46.22$ & $+46.56$ \\
SanSi $r{=}64$ Late & 8 & s43 & W2 & W2 & 92.00 & 80.22 & 92.44 & 92.56 & $+12.22$ & $+12.33$ \\
SanSi $r{=}64$ Late & 8 & s44 & W2 & W2 & 90.56 & 67.78 & 90.44 & 90.44 & $+22.67$ & $+22.67$ \\
\bottomrule
\end{tabular}
}
\end{table}

\end{document}